%% file: main.tex
\documentclass{article}
\usepackage[preprint]{neurips_2026}
\usepackage{times}

\input{math_commands.tex}

\usepackage{hyperref}
\hypersetup{hidelinks}
\usepackage{etoolbox}
\AtBeginEnvironment{thebibliography}{\sloppy\hbadness=10000}
\usepackage{url}

\usepackage{amsmath}
\usepackage{amsfonts}
\usepackage{amssymb}
\usepackage{amsthm}
\usepackage{nicefrac}

\usepackage{aliascnt}

\usepackage{graphicx}
\usepackage{subcaption}
\usepackage{wrapfig}

\usepackage{booktabs}
\usepackage{multirow}
\usepackage{tabularx}
\usepackage{array}
\usepackage{makecell}

\usepackage{algorithm}
\usepackage{algpseudocode}

\usepackage{microtype}
\usepackage{pifont}
\usepackage{xspace}

\usepackage{cleveref}

\theoremstyle{plain}

\newaliascnt{prop}{thm}
\newtheorem{prop}[prop]{Proposition}
\aliascntresetthe{prop}

\newaliascnt{lem}{thm}

\aliascntresetthe{lem}

\newaliascnt{cor}{thm}
\newtheorem{cor}[cor]{Corollary}
\aliascntresetthe{cor}

\theoremstyle{definition}

\newaliascnt{definition}{thm}

\aliascntresetthe{definition}

\newaliascnt{asm}{thm}

\aliascntresetthe{asm}

\newaliascnt{example}{thm}

\aliascntresetthe{example}

\theoremstyle{remark}

\newaliascnt{rem}{thm}

\aliascntresetthe{rem}

\theoremstyle{definition}

\title{Good Sources or Good Matches: Disentangling Source Quality in Language Model Transfer}

\author{%
  Yichen Xu\textsuperscript{1}, Shan Dai\textsuperscript{2}, Yuyang Liang\textsuperscript{2}, Tsz Nam Chan\textsuperscript{3}, Chenhao Ma\textsuperscript{2}\\[4pt]
  \textsuperscript{1}University of California, Berkeley\\
  \textsuperscript{2}The Chinese University of Hong Kong, Shenzhen\\
  \textsuperscript{3}Shenzhen University
}
\usepackage{xcolor}
\usepackage{placeins}
\usepackage{tikz}
\usetikzlibrary{positioning,calc,arrows.meta}
\definecolor{revblue}{rgb}{0,0,0}% revision marks switched off
\newcommand{\rev}[1]{#1}% revision marks switched off
\newenvironment{revblock}{}{}
\newcommand{\revx}[1]{#1}
\newenvironment{revxblock}{}{}
\usepackage{needspace}
\begin{document}

\maketitle

\begin{abstract}
\begin{revxblock}
Data valuation asks what a dataset is worth for training. Existing methods either value data for one target, which needs that target's data, or by the data's own properties, regardless of the tasks it will serve. Neither tells whether a dataset helps many tasks or only tasks like its own, which decides whether it can be valued once or must be valued again for every new task. We call these general value and matched value and measure both. Following the cross-task generalization protocol, we train a model on each dataset, evaluate it on the other tasks, and fit one score per dataset with HodgeRank. This score is general value, the task-specific remainder is matched value, and the source share is the part of the asymmetry between tasks, how much more one task helps another than the reverse, that general value explains. We test this on $15$ text and $28$ math datasets with four models each. Records, the general values measured on past tasks, rank datasets for a held-out task with weighted rank correlation $0.38$ on text and $0.56$ on math (four-model means), against at most $0.24$ and $0.28$ for any baseline, including methods that see the target. If the share is low, a switch falls back to label overlap, which matches datasets by shared label names, and across text models it gains $14.9$ points over random and significantly beats every baseline ($p\le0.024$). The same records pick good two-dataset mixtures, and a pilot model with a fifth of the parameters, or runs stopped at a tenth of their length, give nearly the same general values.
\end{revxblock}

\end{abstract}

\section{Introduction}

\begin{figure}[t]
    \centering
    \includegraphics[width=0.92\linewidth]{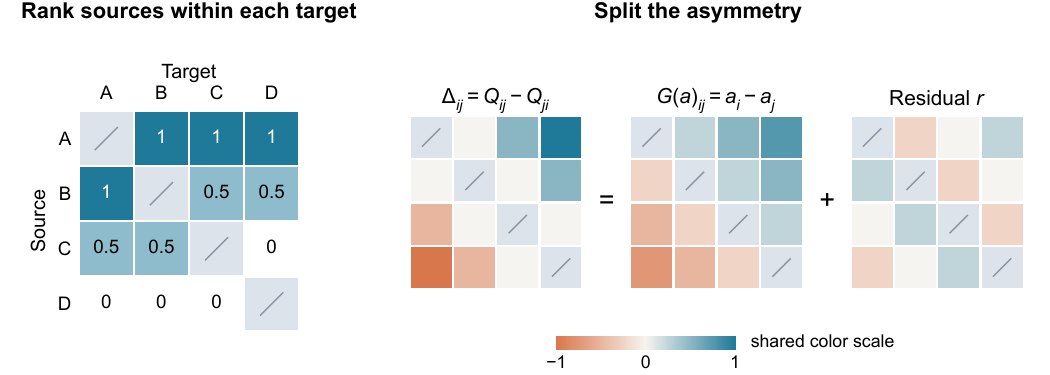}
    \caption{\revx{General value is the HodgeRank score of within-target ranks (left), and HodgeRank separates it from a residual (right). The source share is the fraction of asymmetry that general value explains.}}
    \label{fig:relationship-schematic}
\end{figure}

\begin{revxblock}
\rev{Training data is costly, and anyone who collects, curates, shares, or prices it needs to know what a dataset is worth \citep{ghorbani19,sim22survey,agarwal19market}, often before the tasks it will serve are known. Most valuation methods measure value for a specified target, through a target validation set, target gradients, or a distance to target data \citep{ghorbani19,koh17a,xia24,just23lava,alvarezmelis20,kang23projektor}, so they need data from that target. Target-free methods value data by its own properties, such as label noise or difficulty \citep{kwon23dataoob,ethayarajh22}, and practitioners often fall back on dataset size. These methods do not tell whether a dataset helps many tasks or only tasks like its own. This decides whether a dataset can be valued once or must be valued again for every new task. This matters more as data is bought, licensed, and curated before its uses are known, while the proxies used instead, size and quality scores, have not been checked against measured transfer.}

We study this question in the standard setting of expert libraries for unseen tasks \citep{jang23experts,ostapenko24}, built on the cross-task generalization protocol \citep{ye21crossfit,sanh22t0}. A team holds, or can acquire, a collection of datasets and fine-tunes one adapter on each. For each new task, the team must choose the dataset whose model performs best on it, and a single well-chosen expert can outperform a model trained on hundreds of tasks \citep{jang23experts}. \rev{If the task has labeled data, the team trains on it too, and the question is which other datasets to add, as in intermediate-task transfer \citep{pruksachatkun20,vu20,poth21} and targeted data selection \citep{xia24}. Markets must price data before buyers' tasks are known \citep{agarwal19market}, and curation decides what to collect before any target is fixed \citep{sim22survey}. All these settings value a dataset by how much training on it helps a task, and we use the same measure.} A dataset's value for the task is how well its model performs there compared with models trained on the other datasets. This value has two parts. General value helps many tasks, so a dataset's past record predicts its worth for a new task. Matched value helps only tasks of the same kind, so judging it requires knowing the task. \rev{Transfer studies report sources that help most targets \citep{pruksachatkun20,chang21,jang23experts}, others find that the target matters most \citep{poth21,dymkiewicz25}, and selection methods spend target data to score the match \citep{vu20,poth21,kim23taskweb}. The part of value that carries over has not been measured.}

We give a method that separates the two. Building on \citet{zamir18} and \citet{zhang26sae}, we rank the datasets within each task, and HodgeRank \citep{jiang11} then fits one score per dataset to all comparisons between datasets on the same task. This HodgeRank score is the dataset's general value, which on complete data equals its average rank over past tasks. The part the score leaves unexplained is matched value, which is mutual when two tasks help each other alike and directional when one helps the other more. Transfer is often asymmetric, since one task can help another more than the reverse. HodgeRank applied to this asymmetry gives the source share, the fraction of transfer asymmetry that general value explains (Figure~\ref{fig:relationship-schematic}), which we find predicts whether general value alone or a task-matching rule values data better.

\end{revxblock}

\begin{revxblock}
Section~\ref{sec:measure} derives each rule of the method from one part of the decomposition. Section~\ref{sec:experiments} tests the method on text and math libraries with four models each, holding out each task in turn, against data valuation and selection baselines, and with a small pilot model that values data for a larger one.
\end{revxblock}

\begin{itemize}
    \item \revx{\textbf{A decomposition of data value.} HodgeRank on within-task comparisons splits each dataset's value into a general part and a matched part, mutual or directional, and the source share measures the general part of transfer asymmetry on each model and setup.}
    \item \revx{\textbf{Valuation rules derived from it.} General value gives records, a target-free value learned from transfer \rev{and tested against methods that see the target}. The share decides, in a \emph{switch}, when to fall back to a matched-value rule, such as label overlap (shared label names) or LESS-style (gradient similarity to target examples).}
    \item \revx{\textbf{Results across settings.} On text, the switch significantly beats every baseline, including LESS-style, OTDD, and convex valuation, which need labeled target examples, and records beat random on every model and learning rate.} \rev{On text and math, each with four models, records rank datasets better than every baseline on all six model--benchmark pairs whose share is above a cutoff set by validation on other models. The share also flags the two pairs where a baseline ranks better. Records also pick good two-dataset mixtures and flag redundant pairs.}
    \item \revx{\textbf{Low-cost records.} \rev{Since the general ordering transfers within a model family, a smaller pilot supplies records (Qwen3-1.7B for Qwen3-8B \citep{qwen3}, Qwen3-0.6B for Qwen3-1.7B), a tenth of training suffices, and a new dataset needs only three past tasks.}}
\end{itemize}

\section{Related Work}

\paragraph{\rev{Data valuation.}}
\rev{Data valuation assigns a worth to data \citep{sim22survey}, and existing methods fall into two groups. Target-specific methods measure value for a given target. Data Shapley \citep{ghorbani19} averages marginal contributions to validation performance, influence functions \citep{koh17a} and TracIn \citep{pruthi20} use gradients of a target loss, Datamodels \citep{ilyas22a} fit predictions to training subsets, and LESS \citep{xia24} selects data by gradient similarity to target examples. LAVA \citep{just23lava} and OTDD \citep{alvarezmelis20} use optimal-transport distances to target data, and Projektor \citep{kang23projektor} uses them to predict mixture performance from partially revealed sources. Target-free methods value data by its own properties, such as out-of-bag error \citep{kwon23dataoob}, $\mathcal{V}$-usable information for dataset difficulty \citep{ethayarajh22}, or the diversity of its examples \citep{xu21volume}. Distributional Shapley names its reliance on a known task as an open limitation \citep{ghorbani20dist}, and data markets price data before buyers' tasks are known, assuming past success says little about a new task \citep{agarwal19market}.}

\paragraph{Task relationships and transfer prediction.}
Taskonomy \citep{zamir18} studies directed transfer among visual tasks through target-specific readouts on source representations, using within-target ordinal comparisons to normalize heterogeneous task losses. In NLP, \citet{vu20} investigate cross-task transfer and use task embeddings to identify effective intermediate training tasks. \revx{Intermediate-task studies find that tasks requiring inference often transfer well \citep{pruksachatkun20} and that task type is a cheap signal for choosing intermediate tasks \citep{poth21}.} \rev{Some sources help most targets \citep{chang21,jang23experts}, while a study of LoRA transfer across nine LLMs finds that the target explains $41\%$ of the variance in raw gains and the source $10\%$, and advises choosing the source per target \citep{dymkiewicz25}. Pairwise transfer results have been used to pick key training tasks for zero-shot generalization \citep{zhou23key} and, with similarity to a few target examples, source tasks \citep{kim23taskweb}.} \rev{\citet{zhang26sae} predict how a fixed source shifts performance across domains from sparse-autoencoder features.} For comparison data more generally, HodgeRank \citep{jiang11} extracts a least-squares global ordering and an orthogonal cyclic residual, providing a diagnostic of how well a single ordering explains the observations\rev{, and \citet{balduzzi18} use the same decomposition to evaluate agents across tasks}.

\paragraph{Small-model proxies for data selection.}
Small proxy models guide pretraining mixtures \citep{xie23,liu25regmix} and data selection for larger models \citep{xia24,zeng26convex}.

\rev{\textbf{Our position.} The carry-over of a dataset's value to new tasks has been assumed rather than measured. Valuation defines value against a known target, markets assume past success says little, selection methods spend target data on the match, and transfer studies disagree on whether sources or targets matter. Raw gains mix a source's value with how much a target gains from any training, which dominates their variance \citep{dymkiewicz25} but cannot help choose among sources for one target. We therefore compare sources within each target, measure how much of that comparison carries over, and show that this part alone, with no target data, beats methods that see the target. Empirically, the source share flags when this part is not enough and label names are needed. Coalition methods such as Data Shapley and Datamodels would require training on many combinations of sources, so we compare with methods that value one dataset at a time, as records do. Section~\ref{sec:experiments} tests several methods from each group against records and the switch on both benchmarks.}

\section{Valuing Data by Hodge Decomposition}
\label{sec:measure}

This section defines general and matched value, the source share, and the rules built from them. We use the $15$-task benchmark of \citet{wang23} and follow the standard protocol for cross-task generalization, which trains on some tasks and evaluates on tasks unseen in training \citep{ye21crossfit,wei22flan,sanh22t0,wang22supernat,huang24lorahub}. Each dataset plays two roles. As a source, it is used to fine-tune the base model with LoRA \citep{hu22lora}. As a target, it evaluates the models trained on all other datasets without further training. \rev{As in data selection \citep{xia24}, a dataset's value is the target performance of a model trained on it. All sources for a target share one base model, so a target seen in pretraining raises every candidate alike, and Appendix~\ref{app:scope} tests whether adapter training still interacts with that exposure.}

\paragraph{Within-target ranks.}
Let $A_{ij}$ denote the performance of the model fine-tuned on source task $i$ and evaluated on target task $j$. Metric, difficulty, and score range differ across targets. Raw scores therefore mislead across targets. Take one source and two targets: raw scores and within-target ranks disagree on which target the source helps more for $17.1\%$ of such pairs on LLaMA, and for $21.2\%$ on T5 \citep{raffel20t5}, an encoder-decoder model we use only in Appendix~\ref{app:exp}. We therefore compare each source with the alternatives for its target. With $\mathcal S_j$ the candidate sources for target $j$ and $n_j=|\mathcal S_j|$, define
\[
Q_{ij}=\frac{\operatorname{rank}_j(A_{ij})-1}{n_j-1},
\]
where rank $1$ is the worst source, rank $n_j$ the best, and ties receive average ranks. The percentile $Q_{ij}$ puts every target on one ordinal scale and is invariant to monotone rescaling of each target's scores.

\paragraph{General value and records.} HodgeRank \citep{jiang11} fits one score per item to many pairwise comparisons by least squares and leaves a residual that no single ordering explains. We define general value with it, applied to comparisons between sources on the same target, where on target $j$ source $i$ beats source $k$ by $Q_{ij}-Q_{kj}$. The HodgeRank scores $b$ minimize $\sum_j\sum_{i<k;\,i,k\in\mathcal S_j}\bigl(Q_{ij}-Q_{kj}-b_i+b_k\bigr)^2$. On a complete benchmark of $N$ tasks they are a rescaling of the mean percentile, $b_i=\tfrac{(N-1)^2}{N(N-2)}\bigl(s_i-\tfrac12\bigr)$ (Appendix~\ref{app:theory}), where
\[
s_i=\frac{1}{N-1}\sum_{j\neq i}Q_{ij},
\qquad
E_{ij}=Q_{ij}-s_i.
\]
On this percentile scale, $s_i$ is the general value of dataset $i$, that is, how much it helps a typical task of the benchmark, and $E_{ij}=Q_{ij}-s_i$, its deviation from that mean on target $j$, is its matched value. That is, $E$ is what is left of each entry after removing the dataset's mean, and the rest of this section splits it; Appendix~\ref{app:theory} relates it to the pairwise HodgeRank residual. \rev{Matched value also contains training noise, which we measure across seeds in Section~\ref{sec:value}.} In Figure~\ref{fig:relationship-schematic}, source A ranks first on every target, so $s_A=1$, while B is best for A but halfway for C and D, so $s_B=0.67$ and $E_{BA}=0.33$ is matched value. For a new target, \emph{records} rank candidate datasets by general value computed on a library $\mathcal L$ of past tasks, $s_i^{\mathcal L}=\frac{1}{|\mathcal L|-1}\sum_{j\in\mathcal L\setminus\{i\}}Q_{ij}^{\mathcal L}$, so they use no data from the target and are reused for every later incoming target.

\rev{\paragraph{Matched value and label overlap.} Matched value comes in two kinds, since two tasks can help each other alike or one can help the other more. Rows of $E$ sum to zero, so $E$ is orthogonal to general value. Splitting $E$ into its symmetric part $M=(E+E^\top)/2$ and antisymmetric part $K=(E-E^\top)/2$ gives an exact partition over the off-diagonal entries,
\[
\textstyle\sum_{i\neq j}(Q_{ij}-\tfrac12)^2=\sum_{i\neq j}(s_i-\tfrac12)^2+\sum_{i\neq j}M_{ij}^2+\sum_{i\neq j}K_{ij}^2.
\]
The first term is general value, $M$ is mutual match, and $K$ is directional match. Section~\ref{sec:experiments} shows that mutual match is the larger part of matched value and concentrates within task groups. Task type is visible in label names, for example \emph{positive} and \emph{negative} for sentiment, so \emph{label overlap}, the Jaccard similarity between the label sets of a candidate and the target, estimates matched value without target examples, with ties broken by task-description similarity. Directional match, which neither records nor label overlap targets, is smaller than mutual match on every model (Section~\ref{sec:experiments}), and no simple rule targets it, so both rules leave it out and stay simple.}

\paragraph{\revx{The source share and the switch.}} For distinct tasks, let $\Delta_{ij}=Q_{ij}-Q_{ji}$, so positive $\Delta_{ij}$ means $i$ helps $j$ more than $j$ helps $i$. On text, mean $|\Delta_{ij}|$ is $0.24$--$0.29$. Asymmetry satisfies $\Delta_{ij}=(s_i-s_j)+2K_{ij}$, so it removes mutual match. Applying HodgeRank to $\Delta$, we fit one score per task, $G(b)_{ij}=b_i-b_j$, under the edge inner product $\langle X,Y\rangle_{\mathrm{edge}}=\sum_{i<j}X_{ij}Y_{ij}$ and its norm $\|\cdot\|_{\mathrm{edge}}$ over unordered task pairs.

\begin{prop}[Identification of general effects]
\label{prop:source-general-identification}
\normalfont
For $N\geq3$, the unique minimizer of $\|\Delta-G(b)\|_{\mathrm{edge}}^2$ subject to $\sum_i b_i=0$ is
$a_i=\frac1N\sum_{j\neq i}\Delta_{ij}=\frac{N-1}{N}\bigl(s_i-\frac12\bigr)$.
Writing $r=\Delta-G(a)$, every centered vector $b$ satisfies
$\|\Delta-G(b)\|_{\mathrm{edge}}^2=\|r\|_{\mathrm{edge}}^2+N\|b-a\|_2^2$.
\end{prop}

The best single ordering of asymmetry is therefore the ordering by general value, and the residual $r$ is the asymmetry no ordering explains. Taking $b=0$ gives $\|\Delta\|_{\mathrm{edge}}^2=\|G(a)\|_{\mathrm{edge}}^2+\|r\|_{\mathrm{edge}}^2$, and the source share $\eta_{\mathrm{src}}=\|G(a)\|_{\mathrm{edge}}^2/\|\Delta\|_{\mathrm{edge}}^2$ is the general part of asymmetry (Algorithm~\ref{alg:transfer-diagnostic}). A share near one means that when one task helps another more than the reverse, the reason is mostly that it is the more generally valuable dataset. A share near zero means the asymmetry reflects task-specific match, for example a dataset that helps one particular task much more than that task helps it. Symmetric match cancels in $\Delta$, so the share measures the general part of asymmetry, not of all variation, and its use for choosing a rule is empirical (Section~\ref{sec:lens}). \rev{The \emph{switch} (Algorithm~\ref{alg:workflow}) ranks datasets by records when the share on past tasks reaches a cutoff $\eta^\ast$, and otherwise falls back to a rule for matched value. Any target-specific valuation rule can serve as the fallback. We test label overlap, which needs only label names and is the default, and LESS-style \citep{xia24}, which needs labeled target examples, with $\eta^\ast$ set by leave-one-model-out validation (Appendix~\ref{app:reproducibility}), so no model's cutoff is tuned on its own results.}

\begin{algorithm}[t]
\caption{\revx{General value, matched value, and source share}}
\label{alg:transfer-diagnostic}
\begin{algorithmic}[1]
\Require Transfer scores $A_{ij}$ for $N\geq 3$ tasks, $i\neq j$; higher is better.
\State $Q_{ij}\gets$ percentile of $A_{ij}$ among the sources for target $j$, with average ranks for ties.
\State $s_i\gets \frac{1}{N-1}\sum_{j\neq i}Q_{ij}$ and $E_{ij}\gets Q_{ij}-s_i$ \Comment{HodgeRank general value, matched value}
\State $\Delta_{ij}\gets Q_{ij}-Q_{ji}$ and $a_i\gets \frac{N-1}{N}\bigl(s_i-\frac12\bigr)$
\State $\eta_{\mathrm{src}}\gets \sum_{i<j}(a_i-a_j)^2\big/\sum_{i<j}\Delta_{ij}^2$, or $0$ if $\Delta=0$ \Comment{source share}
\State \Return $s$, $E$, $\eta_{\mathrm{src}}$
\end{algorithmic}
\end{algorithm}

\begin{algorithm}[t]
\caption{\rev{Valuing datasets for a new target}}
\label{alg:workflow}
\begin{algorithmic}[1]
\color{revblue}
\Require Transfer results $A$ among past datasets $\mathcal L$, fallback rule $R$ for the target, cutoff $\eta^\ast$, budget $B$.
\State Compute general values $s$ and share $\eta_{\mathrm{src}}$ from $A$ (Algorithm~\ref{alg:transfer-diagnostic}).
\If{$\eta_{\mathrm{src}}\geq\eta^\ast$}
\State Rank datasets by general value $s_i$.
\Else
\State Rank datasets by $R$, by default label overlap $|Y_i\cap Y_t|/|Y_i\cup Y_t|$ with target labels $Y_t$.
\EndIf
\State Acquire datasets in ranked order until the budget $B$ is spent.
\end{algorithmic}
\end{algorithm}

\paragraph{\revx{Pilot records.}} Records cost one training run per dataset on the target model. A smaller pilot model can supply them when the general ordering transfers between models, and \emph{pilot records} then rank datasets for the target model by general value computed on the pilot, at one small training run per dataset (Section~\ref{sec:transfer-pilot}). Appendix~\ref{app:theory} shows that the pilot should pass on only this ordering unless its asymmetry residual $r$ aligns strongly with the target model's, which it does not in our experiments.

\section{Experiments}
\label{sec:experiments}

We test three claims in turn. A sizable part of data value is general (Section~\ref{sec:decomp}), records built from it value datasets for new tasks better than baselines that see the target (Section~\ref{sec:value}), and the share indicates when matched value must be added (Section~\ref{sec:lens}). Section~\ref{sec:transfer-pilot} then lowers the cost of records.

\subsection{Setup}

\rev{\paragraph{Protocol.} We follow the expert-library protocol of \citet{jang23experts}, in which one adapter is trained per dataset with the base model frozen and one dataset is chosen for each unseen task. Each task takes a turn as the incoming target, as in leave-one-task-out cross-task evaluation \citep{ye21crossfit}, and the other tasks are past datasets whose records are known. Records and the source share use only these past datasets: the incoming task is removed as both source and target, and percentiles are recomputed on the rest. They therefore see no data from the incoming target and are computed once, while most baselines below use its label names, its description, or examples from it, for every new target. The share, and so the switch's choice, is recomputed with each incoming target held out.}

\rev{\paragraph{Benchmarks.} \emph{Text classification} has $15$ tasks on Qwen3-1.7B, Qwen3-8B, LLaMA-2-7B \citep{touvron23llama2} (LLaMA), and Gemma-2-2B \citep{gemma2}, with each source trained as a LoRA adapter for one epoch at learning rate $10^{-3}$ (Appendix~\ref{app:reproducibility}). Each target is scored by rank classification, as T0 does for unseen tasks \citep{sanh22t0}: the model predicts the label with the highest likelihood given the input (Appendix~\ref{app:format}). Exact match would also credit a source for teaching the target's answer words, which inflates general value (Appendix~\ref{app:exp}), so rank classification measures what the data adds to task knowledge. \emph{Math} has $28$ public training datasets. Seventeen are common SFT and benchmark sets such as GSM8K, the MATH subjects, MetaMathQA, and NuminaMath. Eleven were added by a fixed rule: ten because they are very large, uncurated, or have long answers, such as OpenMathInstruct-2, AceMath, WebInstructSub, MathPile, and R1-style reasoning traces, and the small curated LIMO as a size contrast (Appendix~\ref{app:math}). Each trains one LoRA adapter on the same $10^6$ tokens, on Qwen3-1.7B with two training seeds and on Qwen3-0.6B, Qwen3-8B, and Gemma-2-2B with one. Unlike text, math sources and targets differ, so the source share uses the $13$ datasets that serve as both (Appendix~\ref{app:math}): $15$ evaluation sets serve as targets, including SVAMP and ASDiv, which are never trained on, and are scored by the accuracy of generated answers.}

\rev{\paragraph{Metrics.} Each rule ranks the candidate datasets. As in intermediate-task selection \citep{vu20,poth21}, it is judged by the gain over random of its first pick, that is, its accuracy minus the candidate average. Two standard measures judge the whole ranking: NDCG with target accuracy as relevance \citep{vu20,poth21}, and weighted Kendall's $\tau$ between scores and target accuracy, which weights the top of the ranking most, as in transferability estimation \citep{you21logme}. Significance uses paired sign-flip tests over targets. \Cref{tab:all-rules} averages text results over the four models and math results over the two Qwen3-1.7B seeds; Appendix~\ref{app:math} gives each math model.}

\rev{\paragraph{Baselines.} We compare with rules that value a candidate dataset for an incoming target, grouped by the target information they need. \emph{Without target data}, Largest picks the largest dataset, the common size heuristic of intermediate-task selection \citep{vu20,poth21}, and Longest the dataset with the longest examples. Four rules score data quality: $\mathcal V$-usable information \citep{ethayarajh22} values a dataset by how much usable information its inputs hold about its own labels. Perplexity \citep{wenzek20ccnet,marion23} scores how predictable the base model finds it, IFD \citep{li24ifd} by how much its instructions help predict its responses, and Data-OOB \citep{kwon23dataoob} by how well a bagged classifier predicts its examples out of bag. \emph{With label names or a task description}, label overlap and description similarity, the TF-IDF similarity of task instructions, pick the most similar task \citep{poth21}. \emph{With target examples}, nine rules score each source against the target. Three use gradients: LESS-style \citep{xia24} ranks sources by gradient similarity to $100$ labeled target examples, Grad Cos by global gradient cosine \citep{pruthi20}, and convex valuation \citep{zeng26convex} by dataset weights that match the target's mean gradient while discounting redundant sources. LogME \citep{you21logme} and LEEP \citep{nguyen20leep} score how well each source model's features or label predictions fit the target's labels. Four compare the data directly. OTDD \citep{alvarezmelis20} uses the optimal-transport distance between labeled datasets, and SEmb \citep{vu20,poth21} the similarity of mean sentence embeddings, which is also the retrieval rule of \citet{jang23experts}. DSIR \citep{xie23dsir} uses the importance weight of source examples under the target's n-gram distribution, and text similarity uses vocabulary overlap \citep{gururangan20}. Appendix~\ref{app:reproducibility} gives the details of all baselines. On text, LogME, LEEP, and $\mathcal V$-usable information score each dataset's trained adapter, so they pay the same one training run per dataset as records, and LogME and LEEP also run every adapter on labeled examples of each new target. Baselines that use target data skip training but are recomputed for each new target, while records need only a lookup. On math, every baseline that does not need class labels is adapted, with label overlap matching answer types such as number, letter choice, or expression, as label names do for text tasks.}

\begin{table}[t]
\centering
\small
\setlength{\tabcolsep}{6pt}
\begin{tabular}{lcccc}
\toprule
& \multicolumn{3}{c}{\textbf{Ranking variation}} & \textbf{Asymmetry} \\
\cmidrule(lr){2-4}\cmidrule(lr){5-5}
\textbf{Model} & General & Mutual & Directional & Source share \\
\midrule
Qwen3-1.7B & $47.8{\scriptstyle\pm11.3}$ & $31.8{\scriptstyle\pm10.0}$ & $20.3{\scriptstyle\pm6.2}$ & $52.5{\scriptstyle\pm11.5}$ \\
Qwen3-8B & $45.8{\scriptstyle\pm17.8}$ & $27.2{\scriptstyle\pm10.8}$ & $26.9{\scriptstyle\pm10.7}$ & $44.4{\scriptstyle\pm18.9}$ \\
LLaMA & $10.4{\scriptstyle\pm7.9}$ & $47.5{\scriptstyle\pm10.1}$ & $42.1{\scriptstyle\pm9.9}$ & $10.4{\scriptstyle\pm8.1}$ \\
Gemma-2-2B & $17.9{\scriptstyle\pm8.3}$ & $53.9{\scriptstyle\pm7.0}$ & $28.2{\scriptstyle\pm7.1}$ & $22.9{\scriptstyle\pm11.5}$ \\
\bottomrule
\end{tabular}
\caption{\rev{Split of ranking variation into general, mutual, and directional parts, and the source share of asymmetry, in \% on all $15$ tasks per model, $\pm$ task-jackknife standard error.}}
\label{tab:source-asymmetry-decomposition}
\end{table}

\subsection{The general part of data value}
\label{sec:decomp}

\rev{\Cref{tab:source-asymmetry-decomposition} applies the decomposition to all $15$ tasks. General value explains $47.8\%$ and $45.8\%$ of ranking variation, the first term of the partition in Section~\ref{sec:measure}, on the Qwen3 models but only $10.4\%$ on LLaMA and $17.9\%$ on Gemma-2-2B. On these two models matched value dominates and mutual match alone exceeds general value, which is why label names matter most there. Mutual match is at least as large as directional match on every model, so most matched value is invisible to transfer asymmetry. The source share is $52.5\%$ and $44.4\%$ on the Qwen3 models and $10.4\%$ and $22.9\%$ on LLaMA and Gemma-2-2B, against a permutation null with mean $7\%$ and $95$th percentile $11\%$. On math it is $0.34$ and $0.48$ on the two Qwen3-1.7B seeds, $0.36$ on Qwen3-0.6B, $0.28$ on Gemma-2-2B, and $0.26$ on Qwen3-8B (Appendix~\ref{app:math}). Models thus differ in how much of a dataset's value is general, and the share measures this in advance.}

\begin{table}[t]
\renewcommand{\tablename}{\color{revblue}Table}
\color{revblue}
\centering
\small
\setlength{\tabcolsep}{2pt}
\begin{tabular}{lcccccc}
\toprule
& \multicolumn{3}{c}{\textbf{Text classification}} & \multicolumn{3}{c}{\textbf{Math}} \\
\cmidrule(lr){2-4}\cmidrule(lr){5-7}
\textbf{Rule} & \textbf{Gain} & \textbf{NDCG} & \textbf{Weighted $\tau$} & \textbf{Gain} & \textbf{NDCG} & \textbf{Weighted $\tau$} \\
\midrule
\multicolumn{7}{l}{\emph{No target data}} \\
Records (ours) & $\mathbf{+13.1}{\scriptstyle\pm1.9}$ & $\mathbf{0.952}$ & $\mathbf{0.38}{\scriptstyle\pm0.04}$ & $+15.7{\scriptstyle\pm2.7}$ & $\mathbf{0.980}$ & $\mathbf{0.58}{\scriptstyle\pm0.10}$ \\
Data-OOB \citep{kwon23dataoob} & $+3.1{\scriptstyle\pm2.2}$ & $0.906$ & $0.02{\scriptstyle\pm0.06}$ & & & \\
IFD \citep{li24ifd} & $+0.0{\scriptstyle\pm1.1}$ & $0.907$ & $0.03{\scriptstyle\pm0.04}$ & $+6.2{\scriptstyle\pm2.7}$ & $0.913$ & $-0.01{\scriptstyle\pm0.04}$ \\
$\mathcal V$-usable info.\ \citep{ethayarajh22} & $-0.3{\scriptstyle\pm2.4}$ & $0.909$ & $0.09{\scriptstyle\pm0.05}$ & $-7.8{\scriptstyle\pm2.4}$ & $0.873$ & $-0.22{\scriptstyle\pm0.06}$ \\
Perplexity \citep{marion23} & $-2.4{\scriptstyle\pm0.8}$ & $0.890$ & $-0.02{\scriptstyle\pm0.04}$ & $\mathbf{+15.8}{\scriptstyle\pm2.7}$ & $0.941$ & $0.32{\scriptstyle\pm0.04}$ \\
Longest & $-3.1{\scriptstyle\pm2.2}$ & $0.898$ & $0.03{\scriptstyle\pm0.03}$ & $-2.7{\scriptstyle\pm1.0}$ & $0.887$ & $0.04{\scriptstyle\pm0.04}$ \\
Largest \citep{poth21} & $-6.1{\scriptstyle\pm2.0}$ & $0.885$ & $-0.14{\scriptstyle\pm0.04}$ & $+11.1{\scriptstyle\pm1.9}$ & $0.931$ & $0.27{\scriptstyle\pm0.04}$ \\
\midrule
\multicolumn{7}{l}{\emph{Target label names or task description}} \\
Switch + label overlap (ours) & $\mathbf{+14.9}{\scriptstyle\pm2.2}$ & $\mathbf{0.959}$ & $\mathbf{0.42}{\scriptstyle\pm0.04}$ & $\mathbf{+15.7}{\scriptstyle\pm2.7}$ & $\mathbf{0.980}$ & $\mathbf{0.58}{\scriptstyle\pm0.10}$ \\
Description similarity \citep{poth21} & $+10.7{\scriptstyle\pm3.0}$ & $0.945$ & $0.24{\scriptstyle\pm0.07}$ & $+4.4{\scriptstyle\pm1.7}$ & $0.906$ & $0.05{\scriptstyle\pm0.04}$ \\
Label overlap \citep{poth21} & $+9.5{\scriptstyle\pm3.2}$ & $0.939$ & $0.19{\scriptstyle\pm0.06}$ & $+3.2{\scriptstyle\pm1.3}$ & $0.917$ & $0.13{\scriptstyle\pm0.06}$ \\
\midrule
\multicolumn{7}{l}{\emph{Target examples (labeled; SEmb, DSIR, and text similarity use unlabeled)}} \\
Switch + LESS-style (ours) & $\mathbf{+13.8}{\scriptstyle\pm2.1}$ & $\mathbf{0.952}$ & $\mathbf{0.37}{\scriptstyle\pm0.03}$ & $\mathbf{+15.7}{\scriptstyle\pm2.7}$ & $\mathbf{0.980}$ & $\mathbf{0.58}{\scriptstyle\pm0.10}$ \\
LESS-style \citep{xia24} & $+9.7{\scriptstyle\pm2.7}$ & $0.933$ & $0.17{\scriptstyle\pm0.05}$ & $-3.3{\scriptstyle\pm2.6}$ & $0.887$ & $-0.09{\scriptstyle\pm0.05}$ \\
Convex valuation \citep{zeng26convex} & $+8.4{\scriptstyle\pm2.1}$ & $0.930$ & $0.14{\scriptstyle\pm0.03}$ & $+2.9{\scriptstyle\pm2.1}$ & $0.907$ & $0.01{\scriptstyle\pm0.04}$ \\
LEEP \citep{nguyen20leep} & $+7.5{\scriptstyle\pm2.6}$ & $0.940$ & $0.22{\scriptstyle\pm0.06}$ & & & \\
Grad Cos \citep{pruthi20} & $+6.1{\scriptstyle\pm3.5}$ & $0.930$ & $0.16{\scriptstyle\pm0.05}$ & $+2.2{\scriptstyle\pm1.3}$ & $0.910$ & $0.02{\scriptstyle\pm0.05}$ \\
LogME \citep{you21logme} & $+5.8{\scriptstyle\pm1.8}$ & $0.935$ & $0.24{\scriptstyle\pm0.07}$ & & & \\
OTDD \citep{alvarezmelis20} & $+5.8{\scriptstyle\pm2.6}$ & $0.927$ & $0.22{\scriptstyle\pm0.04}$ & $+1.3{\scriptstyle\pm3.1}$ & $0.913$ & $0.13{\scriptstyle\pm0.04}$ \\
SEmb \citep{poth21} & $+5.6{\scriptstyle\pm3.3}$ & $0.925$ & $0.14{\scriptstyle\pm0.04}$ & $+1.8{\scriptstyle\pm2.3}$ & $0.915$ & $0.11{\scriptstyle\pm0.05}$ \\
DSIR \citep{xie23dsir} & $+4.4{\scriptstyle\pm3.3}$ & $0.920$ & $0.08{\scriptstyle\pm0.04}$ & $+6.2{\scriptstyle\pm2.7}$ & $0.905$ & $-0.01{\scriptstyle\pm0.05}$ \\
Text similarity \citep{gururangan20} & $+2.8{\scriptstyle\pm2.7}$ & $0.914$ & $0.11{\scriptstyle\pm0.05}$ & $+0.3{\scriptstyle\pm2.3}$ & $0.919$ & $0.13{\scriptstyle\pm0.05}$ \\
\bottomrule
\end{tabular}
\caption{\rev{Valuing datasets for a held-out target (mean $\pm$ s.e., $15$ targets; empty: not applicable). On text, the switch with label overlap significantly beats every baseline on gain, NDCG, and weighted $\tau$ (paired sign-flip $p\le0.024$).}}
\label{tab:all-rules}
\end{table}

\begin{figure}[t]
\renewcommand{\figurename}{\color{revblue}Figure}
\centering
\includegraphics[width=0.94\linewidth]{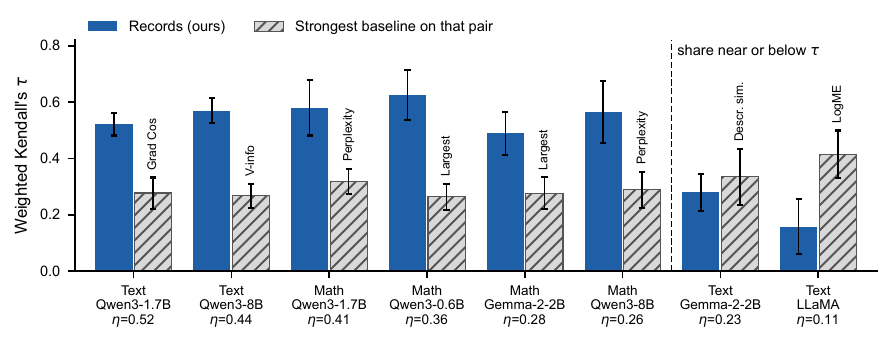}
\caption{\rev{Ranking quality of records and of the strongest of $14$ to $17$ baselines on each model and benchmark, ordered by the source share $\eta$ (mean $\pm$ s.e.\ over the $15$ targets of each pair).}}
\label{fig:pairs}
\end{figure}

\subsection{Valuing datasets for an incoming target}
\label{sec:value}

\rev{\paragraph{Main results.} With no target data, records beat random on every model, by $6.9$ to $23.8$ points, closing $40\%$ to $93\%$ of the gap between random selection and the best candidate. They gain $13.1$ points over random on average, while the six other target-free rules, which score dataset quality, size, or length, gain at most $3.1$ (\Cref{tab:all-rules}). Records also rank the whole library best: their weighted $\tau$ ($0.38$) is higher than that of every baseline, including those that see target examples ($p\le0.027$), and twice that of label overlap ($0.19$). On the first pick, records beat OTDD ($p=0.008$), SEmb ($p=0.013$), Grad Cos ($p=0.034$), DSIR ($p=0.011$), LogME ($p=0.003$), LEEP ($p=0.027$), and text similarity ($p=0.006$), all of which see target examples, but not significantly LESS-style or convex valuation. The switch is the best rule overall, with $14.9$ points over random, at least $9.2$ points on every model, and the highest NDCG and weighted $\tau$, and it significantly beats every baseline on gain, NDCG, and weighted $\tau$ ($p\le0.024$). With LESS-style as the fallback, the switch beats LESS-style alone by $4.1$ points ($p=0.023$), so it improves both fallbacks we test. Measured transfer thus says more about value than distance or gradient similarity to the target.}

\rev{\paragraph{Math fine-tuning.} On Qwen3-1.7B the math share is $0.34$ and $0.48$ on the two seeds, above the cutoff $\eta^\ast\approx0.24$ (Section~\ref{sec:lens}), so the switch follows records, which gain $15.7$ points over random (\Cref{tab:all-rules}). Records and perplexity both pick AceMath first on nearly every target and so tie on the first pick, but perplexity ranks the rest worse (weighted $\tau$ $0.32$ against $0.58$). Without AceMath, records gain $11.7$ points against $2.4$ ($p=0.001$), and when each target chooses from random subsets of $5$ to $20$ candidates, records lead perplexity by $2.3$ to $6.2$ points ($p\le0.002$). The largest dataset trails records by $4.6$ points ($p=0.015$), the longest answers fall below random, and similarity and gradient rules gain at most $6.2$, so neither size nor resemblance to the target substitutes for measured transfer. With the target's family (MATH subjects or the rest) hidden, records still gain $8.7$ and $6.5$ points on the two seeds ($p\le0.004$).}

\rev{\paragraph{Across models and benchmarks.} On all six model--benchmark pairs whose share is above $\eta^\ast$, records rank datasets better than every baseline (\Cref{fig:pairs}; $p\le0.008$ against every baseline; \Cref{tab:math-all,tab:math-models}). Their weighted $\tau$ is $0.49$--$0.63$ against at most $0.32$ for the strongest baseline, and the means over the four math models are $0.56$ against $0.28$. The strongest baseline changes from pair to pair, so no single proxy is reliable. One strong dataset can let a proxy match records on the first pick, as perplexity does on Qwen3-0.6B and Qwen3-1.7B and size on Gemma-2-2B. Perplexity even leads by $2.2$ points on Qwen3-8B ($p=0.03$), but proxies rank the rest poorly. The two pairs where a baseline ranks better, LLaMA and Gemma-2-2B on text, have the lowest held-out shares ($0.11$ and $0.23$), so the share flags where records alone fall short (Section~\ref{sec:lens}).}

\rev{\paragraph{Beyond shared labels and task families.} General value is distinct from label sharing. On $10$ to $15$ of the $15$ text targets per model, the dataset records pick shares no label with the target, so label overlap would never choose it. Still, $39$ of these $48$ picks beat random, with a mean gain of $10.7\pm1.7$ points over all $48$ (\Cref{tab:examples}), and the largest gains, $26$ to $40$ points, come from tasks of a different type, such as MNLI for DBpedia on Qwen3-1.7B. If a target's whole family (sentiment, inference, topic, or other) is removed from both the past tasks and the candidates, records still beat random by $9.0\pm1.2$ points ($p<0.001$), on every model except LLaMA, whose share is lowest. The largest dataset gains $-4.2$ and label overlap $+4.5$, and records' lead over label overlap is not significant ($p=0.10$). Ranking within targets matters too: averaging raw accuracy over past targets, instead of percentiles, gains only $10.0$ points, less than records ($p=0.024$; \Cref{tab:history}).}

\rev{\paragraph{Beyond size and quality.} General value sits in a few datasets, and which ones depends on the model (\Cref{fig:general-value} in Appendix~\ref{app:more}): inference on the Qwen3 models, sentiment on LLaMA, and COPA and Yelp on Gemma-2-2B. It follows neither size, since DBpedia, the largest text dataset, is below average on every model, nor perplexity, IFD, or Data-OOB ($|\rho|\le0.39$, with varying signs), and equal training tokens per dataset give nearly the same records (Appendix~\ref{app:scope}).}

\rev{\paragraph{Stability across seeds.} Over three Qwen3-1.7B seeds, records stay $13.5$, $10.5$, and $14.6$ points above random ($p\le0.003$), general values correlate at $0.58$--$0.75$ between seeds (\Cref{tab:seed-parts}), and top-$3$ shortlists built on one seed beat random on the others in all six directions ($p\le0.025$). Matched value is mostly signal too: mutual match correlates at $0.53$--$0.83$ between seeds ($p<0.001$; \Cref{tab:seed-parts}).}

\rev{\paragraph{Mixtures of two datasets.} The same records also guide mixtures. We trained Qwen3-1.7B on all $105$ pairs of datasets and held out each target in turn. Pairs ranked high by the mean general value of their two datasets make the best mixtures: the top ten gain $14.7$ points more than the bottom ten, ahead of LESS-style, which sees the target. Matched value tells which datasets overlap: pairs that help the same tasks gain least from mixing. Measured by how much a mixture beats the better of its two datasets, the pairs whose matched-value profiles are least alike gain $5.0$ points more than the most redundant ones, with no target or mixture data (Appendix~\ref{app:mix}).}

\begin{figure}[t]
\renewcommand{\figurename}{\color{revblue}Figure}
\centering
\includegraphics[width=\linewidth]{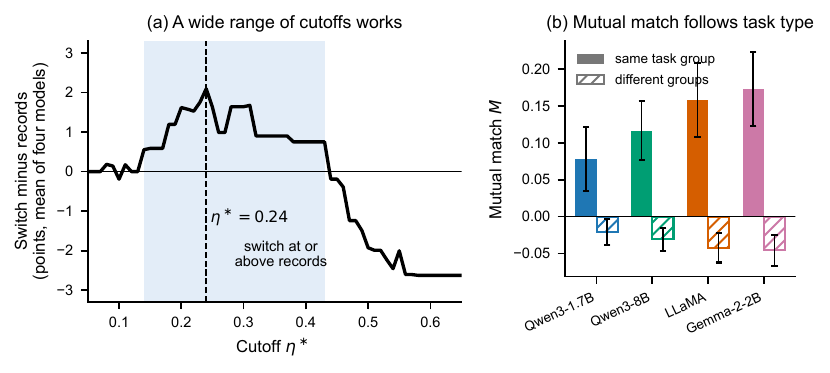}
\caption{\rev{(a) Switch minus records, averaged over the four text models, as the cutoff $\eta^\ast$ varies; any $\eta^\ast$ from $0.14$ to $0.43$ (shaded) keeps the switch at or above records, so the cutoff need not be tuned finely. (b) Mutual match is higher within task groups than across them, so label names capture it.}}
\label{fig:mechanism}
\end{figure}

\begin{table}[t]
\renewcommand{\tablename}{\color{revblue}Table}
\color{revblue}
\centering
\small
\setlength{\tabcolsep}{5pt}
\begin{tabular}{lccccccc}
\toprule
\textbf{Rate (seeds)} & \textbf{Share} & \textbf{Largest} & \textbf{Label overlap} & \textbf{Convex} & \textbf{Records} & \textbf{Switch} & \textbf{Oracle} \\
\midrule
$10^{-3}$ ($3$) & $41\%$ & $-9.5{\scriptstyle\pm2.2}$ & $+11.1{\scriptstyle\pm3.4}$ & $+4.5{\scriptstyle\pm4.7}$ & $\mathbf{+12.8}{\scriptstyle\pm2.6}$ & $\mathbf{+12.8}{\scriptstyle\pm2.6}$ & $+20.9{\scriptstyle\pm2.6}$ \\
$5\times10^{-4}$ ($3$) & $29\%$ & $-1.7{\scriptstyle\pm2.0}$ & $+6.1{\scriptstyle\pm3.2}$ & $+4.4{\scriptstyle\pm3.5}$ & $\mathbf{+6.9}{\scriptstyle\pm1.2}$ & $+5.1{\scriptstyle\pm1.3}$ & $+16.9{\scriptstyle\pm2.4}$ \\
$2\times10^{-4}$ ($3$) & $15\%$ & $+0.8{\scriptstyle\pm2.1}$ & $+3.7{\scriptstyle\pm2.8}$ & $+3.2{\scriptstyle\pm2.5}$ & $\mathbf{+3.9}{\scriptstyle\pm1.5}$ & $+3.7{\scriptstyle\pm2.8}$ & $+13.2{\scriptstyle\pm2.3}$ \\
\bottomrule
\end{tabular}
\caption{\rev{Learning rate on Qwen3-1.7B. Gain over random on incoming targets, averaged over seeds, $\pm$ standard error over targets; bold marks the best rule, convex valuation also uses target examples, and the oracle picks the best source per target. Records are the best rule, or tie for it, at every rate.}}
\label{tab:lr}
\end{table}

\needspace{5\baselineskip}
\subsection{Choosing between general and matched value}
\label{sec:lens}

\rev{\paragraph{The share decides the rule.} Label overlap matters most where the share is low, as on LLaMA and Gemma-2-2B, where data from the same task group helps far more often than data from other groups ($41\%$ vs.\ $7\%$ and $57\%$ vs.\ $27\%$ of pairs). Mutual match is also higher within task groups on all four models, by $0.10$ to $0.22$ over pairs from different groups (\Cref{fig:mechanism}b; permutation $p\le0.02$). Across thirteen runs over models, seeds, and the learning rates of the next paragraph, the higher the share, the more records beat label overlap (Spearman $0.58$, $p=0.037$). Leave-one-model-out validation sets $\eta^\ast=0.23$--$0.24$ (Appendix~\ref{app:reproducibility}). Any $\eta^\ast$ from $0.14$ to $0.43$ keeps the switch at or above records (\Cref{fig:mechanism}a), and on the nine runs never used to set $\eta^\ast$, the second Gemma-2-2B seed and the eight extra learning-rate runs, the switch matches or beats records on five. It falls behind mostly when the share is just above $\eta^\ast$ ($0.24$--$0.27$), where records alone are safer. On the six runs with a share below $\eta^\ast$ (LLaMA, both Gemma-2-2B seeds, and the three $2\times10^{-4}$ seeds), the switch, which uses label overlap on most of their targets, leads records by $3.3$ points on average and on four of the six runs ($p=0.10$). The switch keeps records on both Qwen3 models, uses label overlap on LLaMA, and mixes the two on Gemma-2-2B.}

\rev{\paragraph{The share follows the training setup.} A second Gemma-2-2B seed has a share of $14\%$, so the switch uses label overlap, stays $10.1$ points above random, and beats records ($p=0.007$). Records beat random at every learning rate, by $12.8$, $6.9$, and $3.9$ points at $10^{-3}$, $5\times10^{-4}$, and $2\times10^{-4}$ ($p\le0.002$; \Cref{tab:lr}), and are the best rule at each. General values are stable within a setup ($0.66$--$0.84$ between the three $2\times10^{-4}$ seeds) but change between distant rates, so records should come from the setup in use. The share tracks this change. At $2\times10^{-4}$ it falls to $14$--$16\%$, below $\eta^\ast$ for every incoming target, and the switch moves to label overlap, which ties records there ($+3.7$ against $+3.9$). A LESS-style fallback does no better ($+12.8$, $+5.4$, and $+3.9$), so at lower learning rates no target-matched rule beats records.}

\rev{\paragraph{A modest general part still selects well.} Averaging over past targets cancels most matched value, so even where only $10\%$ (LLaMA) or $18\%$ (Gemma-2-2B) of ranking variation is general, records beat random by $6.9$ and $8.3$ points, so general value is worth estimating on every model.}

\begin{figure}[t]
\renewcommand{\figurename}{\color{revblue}Figure}
\centering
\includegraphics[width=\linewidth]{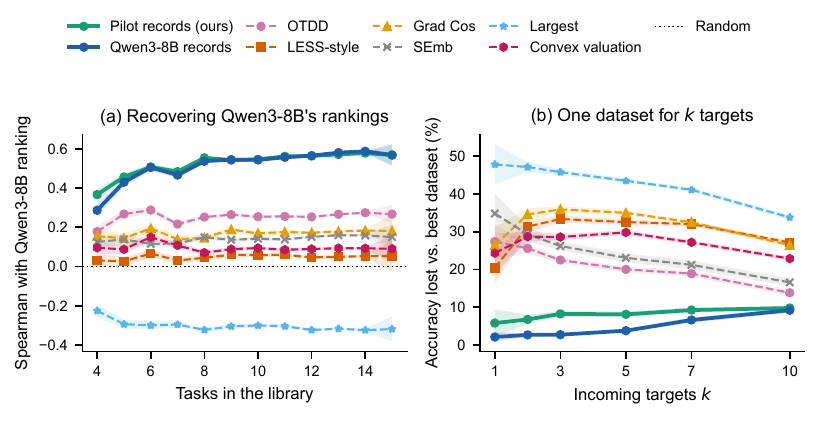}
\caption{\rev{Qwen3-1.7B pilot records used for Qwen3-8B. (a) Agreement with Qwen3-8B's rankings. (b) Accuracy lost against the best dataset when one dataset serves $k$ targets.}}
\label{fig:pilot-ll}
\end{figure}

\subsection{Lowering the cost of records}
\label{sec:transfer-pilot}

Records cost one training run per dataset on the target model. Three savings keep their value: a smaller pilot model of the same family, runs stopped at a tenth of their length, and scoring a new dataset on a few past tasks.

\rev{\paragraph{Smaller pilot model.} A pilot of the same family supplies records at a fraction of the compute. On text, Qwen3-1.7B, with a fifth of Qwen3-8B's parameters, recovers Qwen3-8B's rankings as well as Qwen3-8B's own records (within-target Spearman $0.57$ for both), against $0.27$ for OTDD and at most $0.18$ for any other baseline (\Cref{fig:pilot-ll}a). Unlike the rank classification used elsewhere, this test scores transfer by exact match, as the pilot runs were scored; pilot and target records use the same scoring, so the comparison between them is fair. For one target, pilot records gain $20.7\pm1.7$ points over random, within $3.1$ of Qwen3-8B's own, and beat LESS-style by $10.1$ points ($p=0.003$) and OTDD by $15.3$ ($p<0.001$), which use labeled examples. If a single dataset is chosen for several held-out targets together, the dataset pilot records pick scores $5.8$--$8.1\%$ below the best single dataset, and every baseline's pick at least $20\%$ below (\Cref{fig:pilot-ll}b). On math, general values correlate at $0.89$ between Qwen3-1.7B and Qwen3-8B and at $0.88$ between Qwen3-0.6B and Qwen3-1.7B. On catalogs of five candidates pilot records gain $10.3$ and $10.1$ points over random, as much as each model's own records, against at most $4.4$ for perplexity and the largest dataset ($p\le0.001$). Keeping only the pilot's ordering, without its residual, also predicts the asymmetry of every larger model better than the pilot's full asymmetry (by $1.2\%$ to $27.9\%$), as Corollary~\ref{cor:pilot-residual-transfer} in Appendix~\ref{app:theory} predicts when residuals do not align. General value sits in different datasets across families (\Cref{fig:general-value}), so a pilot should come from the target model's family, as the encoder-decoder T5 also shows (Appendix~\ref{app:exp}).}

\rev{\paragraph{Shorter runs.} Records also need not come from complete runs. Adapters stopped at a tenth of their $10^6$ tokens give records that match those of complete runs on the $17$ common math datasets (gain $10.7$ against $9.7$ and weighted $\tau$ $0.43$ against $0.46$, both $p\ge0.12$). They also beat perplexity on gain, NDCG, and weighted $\tau$ ($p\le0.002$), so a tenth of the training gives nearly the same value.}

\rev{\paragraph{New datasets and budgets.} A new dataset needs one run, and its scores on three past tasks predict its rank on the others (Spearman $0.71$--$0.79$ on Qwen3), so a library grows cheaply. Under a size-priced budget, acquiring datasets in the switch's order beats every baseline at every budget, by up to $14.6$ points over a random order against at most $9.5$ (\Cref{fig:budget}), and records reach a helpful dataset with $43\%$ fewer training examples than largest-first ordering (Appendix~\ref{app:cost}).}

\section{Conclusion}

\begin{revxblock}
We asked how much of a dataset's value carries over to new tasks. HodgeRank on within-target ranks separates a general part from a matched part, and the source share measures how much of the asymmetry between tasks is general. Records value datasets for new tasks and task families with no target data, and the switch adds label overlap where the share is low. \rev{On text classification and math fine-tuning, each over four models, records rank datasets better than every baseline, including baselines that see the target, wherever the share is above the cutoff, and the source share flags in advance the pairs where they do not.

\textbf{Implications.} A dataset's value is not one number fixed at collection time. Part of it travels with the dataset, part depends on the task it is matched with, and the balance depends on the model and training setup. Data acquired or priced before its uses are known is therefore best valued by measured transfer to past tasks, not by size, length, or quality scores, which each fail on one of our benchmarks. One training run per dataset, possibly on a smaller pilot or stopped early, gives a value reused for every later task, and the source share empirically flags when a target-specific match is needed.

\textbf{Scope.} General value is relative to the tasks served. We test $15$ classification tasks and $28$ math datasets, each set of records comes from one training setup, and each dataset is valued alone or in pairs. Larger mixtures, full fine-tuning, reinforcement learning, and code are natural next steps.}
\end{revxblock}

\subsection*{AI use statement}

Generative AI tools were used for language \revx{editing,} code debugging\revx{, implementing analyses, helping design experiments, and helping interpret results}. All changes were reviewed and verified by the authors, who take full responsibility for the final manuscript \revx{and all reported results}.

\subsection*{Ethics statement}

This work uses existing public benchmarks and involves no new data collection or human participants.

\subsection*{Reproducibility statement}

Experimental details and proofs are provided in the appendix. Code, the transfer matrices of all models, seeds, and learning rates, baseline scores, and scripts that reproduce the main tables are available at \url{https://github.com/Xyc-arch/good-sources-good-matches}.

\bibliography{iclr2027_conference}
\bibliographystyle{iclr2027_conference}

\appendix

\counterwithin{figure}{section}
\counterwithin{table}{section}

\setcounter{thm}{0}
\renewcommand{\thethm}{A.\arabic{thm}}

\setcounter{prop}{0}
\renewcommand{\theprop}{A.\arabic{prop}}

\setcounter{lem}{0}
\renewcommand{\thelem}{A.\arabic{lem}}

\setcounter{cor}{0}
\renewcommand{\thecor}{A.\arabic{cor}}

\section*{Appendix}

\section{Theory}
\label{app:theory}

\paragraph{\rev{Closed form of HodgeRank general value.}} \rev{With $N$ tasks and complete within-target percentiles, sources $i$ and $k$ are compared on the $N-2$ targets that exclude both, so the normal equations of the least-squares problem in Section~\ref{sec:measure} are $(N-2)(NI-\mathbf 1\mathbf 1^\top)b=c$, with
\[
c_i=\sum_{j\neq i}\sum_{k\in\mathcal S_j\setminus\{i\}}(Q_{ij}-Q_{kj})=(N-1)\sum_{j\neq i}Q_{ij}-\frac{(N-1)^2}{2}=(N-1)^2\Bigl(s_i-\frac12\Bigr),
\]
since percentiles average $\tfrac12$ within each target. The centered solution is therefore $b_i=\tfrac{(N-1)^2}{N(N-2)}\bigl(s_i-\tfrac12\bigr)$, so HodgeRank and the average percentile give the same ordering, and the general value $s_i$ is the HodgeRank score on the percentile scale, up to a positive constant factor and a shift. Matched value $E_{ij}=Q_{ij}-s_i$ is the residual after removing each dataset's mean percentile. It differs from the pairwise HodgeRank residual $Q_{ij}-Q_{kj}-(b_i-b_k)$, which changes with the scale of $b$, but both leave the same ordering $s$, and only $E$ splits into the symmetric and antisymmetric parts of Section~\ref{sec:measure}.}

\begin{proof}[Proof of Proposition~\ref{prop:source-general-identification}]
Average ranks give $\sum_{j\neq i}Q_{ji}=(N-1)/2$ for every target $i$. Hence
\[
\frac1N\sum_{j\neq i}\Delta_{ij}
=
\frac1N\left(\sum_{j\neq i}Q_{ij}-\frac{N-1}{2}\right)
=
\frac{N-1}{N}\left(s_i-\frac12\right).
\]
Define $a$ by this expression. Antisymmetry of $\Delta$ implies $\sum_i a_i=0$, and therefore
\[
\sum_{j\neq i}r_{ij}
=
\sum_{j\neq i}\Delta_{ij}
-
\sum_{j\neq i}(a_i-a_j)
=
Na_i-Na_i
=
0.
\]
For any vector $c$, antisymmetry of $r$ yields
\[
\langle r,G(c)\rangle_{\mathrm{edge}}
=
\sum_{i<j}r_{ij}(c_i-c_j)
=
\sum_i c_i\sum_{j\neq i}r_{ij}
=
0.
\]
Moreover,
\[
\|G(c)\|_{\mathrm{edge}}^2
=
\sum_{i<j}(c_i-c_j)^2
=
N\|c\|_2^2-\left(\sum_i c_i\right)^2.
\]
For centered $b$, the vector $a-b$ is centered. Using $\Delta-G(b)=r+G(a-b)$ and orthogonality,
\[
\|\Delta-G(b)\|_{\mathrm{edge}}^2
=
\|r\|_{\mathrm{edge}}^2+\|G(a-b)\|_{\mathrm{edge}}^2
=
\|r\|_{\mathrm{edge}}^2+N\|a-b\|_2^2.
\]
The minimum is attained uniquely at $b=a$.
\end{proof}

\paragraph{Value of pilot residuals.} For pilot $P$ and target model $M$ on the same $N$ tasks, Algorithm~\ref{alg:transfer-diagnostic} gives $\Delta^X=G(a^X)+r^X$. Predicting $\Delta^M$ from the full pilot asymmetry $\Delta^P$ or from its ordering $G(a^P)$ alone gives errors $L_{\mathrm{full}}=\|\Delta^M-\Delta^P\|_{\mathrm{edge}}^2/\binom{N}{2}$ and $L_{\mathrm{src}}=\|\Delta^M-G(a^P)\|_{\mathrm{edge}}^2/\binom{N}{2}$, and the orthogonality in Proposition~\ref{prop:source-general-identification} isolates the pilot residual, as the following corollary shows.

\begin{cor}[Value of pilot residuals]
\label{cor:pilot-residual-transfer}
\normalfont
$L_{\mathrm{src}}-L_{\mathrm{full}}=\bigl(2\langle r^M,r^P\rangle_{\mathrm{edge}}-\|r^P\|_{\mathrm{edge}}^2\bigr)/\binom{N}{2}$, so the full pilot predicts better if and only if $2\langle r^M,r^P\rangle_{\mathrm{edge}}>\|r^P\|_{\mathrm{edge}}^2$, which needs strong alignment.
\end{cor}

Positive alignment alone is therefore not enough for the pilot residual to help.

\begin{proof}[Proof of Corollary~\ref{cor:pilot-residual-transfer}]
By Proposition~\ref{prop:source-general-identification}, both residuals are orthogonal to every source-difference matrix. Since $a^M-a^P$ is centered,
\[
\begin{aligned}
\binom N2 L_{\mathrm{src}}
&=
N\|a^M-a^P\|_2^2+\|r^M\|_{\mathrm{edge}}^2,\\
\binom N2 L_{\mathrm{full}}
&=
N\|a^M-a^P\|_2^2+\|r^M-r^P\|_{\mathrm{edge}}^2.
\end{aligned}
\]
Subtracting gives
\[
\begin{aligned}
\binom N2\bigl(L_{\mathrm{src}}-L_{\mathrm{full}}\bigr)
&=
\|r^M\|_{\mathrm{edge}}^2-\|r^M-r^P\|_{\mathrm{edge}}^2\\
&=
2\langle r^M,r^P\rangle_{\mathrm{edge}}
-\|r^P\|_{\mathrm{edge}}^2.
\end{aligned}
\]
The strict improvement criterion follows immediately.
\end{proof}

\section{Experimental Setup}
\label{app:reproducibility}

The $15$ tasks of the benchmark adopted by \citet{wang23} are Yelp, Amazon, DBpedia, Yahoo Answers, AG News, MNLI, QQP, RTE, SST-2, WiC, CB, COPA, MultiRC, BoolQ, and IMDB. Each source-adapter training run starts from the corresponding base checkpoint and uses its source-task configuration. The resulting adapter is evaluated on all other tasks using a shared evaluation configuration, \revx{producing $210$ directed transfer scores for each of the models.} 

All launch scripts specify one epoch, learning rate $10^{-3}$, a constant schedule, and zero warmup steps. T5-large uses a per-device training batch size of $8$ with $4$ gradient-accumulation steps; LLaMA\revx{, Gemma-2-2B,} and both Qwen models use batch size $1$ with $8$ accumulation steps. With $G$ data-parallel workers, the nominal effective batch sizes are $32G$ and $8G$, respectively. \revx{We use $G=2$ for Qwen3-1.7B, Qwen3-8B, and Gemma-2-2B and $G=3$ for LLaMA. Added seeds use one worker with $16$ accumulation steps.} Maximum source and target lengths are $512$ and $50$. Instructions include task and dataset names. \revx{Qwen and Gemma-2-2B train in BF16} without added regularization.

Exact-match evaluation of T5 generates up to $50$ tokens with the final adapter.

\begin{revblock}
\paragraph{Rank classification.}
\label{app:format}
For each source adapter and target, we merge the adapter into the base weights and score every target label by the summed token log-likelihood of the label given the task prompt, then predict the highest-scoring label. This uses target label names but no target examples for selection. We evaluate up to $500$ test examples per target on Qwen3-1.7B and $200$ on the other models, sampled with a fixed seed, and the same examples for all sources. \rev{Label calibration subtracts each label's mean score over the evaluated examples, removing a fixed preference for any one label. Scores can still depend on label wording, tokenization, label length, and the prompt, which are fixed across the sources compared for each target, although the same prompt can affect different adapters differently.}

\paragraph{LESS-style baseline.} We adapt LESS \citep{xia24} to dataset selection. We warm up a rank-$8$ LoRA adapter on $40$ examples per source, compute per-example gradients on $200$ source examples with Adam preconditioning and on $100$ labeled target examples, project them to $8{,}192$ dimensions, and score each source by the mean of the top $10\%$ of per-example cosine similarities.

\paragraph{Other baselines.} Perplexity, IFD, and Data-OOB use the base model on $200$ examples of each dataset. Perplexity is the mean token loss of the response, IFD the mean ratio of the response loss with and without the instruction, and Data-OOB the out-of-bag accuracy of $50$ bagged logistic regressions on mean last-layer features. LogME and LEEP merge each source adapter into the base model and score $100$ labeled training examples of the target, LogME on mean last-layer features and LEEP on the first-token probabilities of the source's labels. $\mathcal V$-usable information, OTDD, Grad Cos, SEmb, DSIR, and text similarity follow the definitions and settings of their original papers. Convex valuation follows \citet{zeng26convex}. It averages plain LoRA gradients, projected as for LESS-style, over the same source and target examples, solves $\min_\beta \tfrac12\beta^\top K\beta-c^\top\beta+\lambda\|\beta\|_1$ with $K$ the Gram matrix of source gradients and $c$ their inner products with the target gradient, and ranks sources by $\beta$. We use the default $\lambda=10^{-2}$ after scaling $K$ by its mean diagonal. The values $\lambda=10^{-3}$ and $10^{-1}$ give gains of $7.3$ and $10.1$ points, both below the $13.1$ of records.

\paragraph{Switch.} The switch computes the source share without the held-out target and compares it with a cutoff $\eta^\ast$. At or above $\eta^\ast$ it follows records, and below $\eta^\ast$ it picks the source with the highest label overlap, breaking ties by task-description similarity. We set $\eta^\ast$ by leave-one-model-out validation, so for each model $\eta^\ast$ maximizes mean gain on the other three models over a grid from $0.05$ to $0.65$, taking the median of tied values. This gives $0.24$ for Qwen3-1.7B, Qwen3-8B, and LLaMA and $0.23$ for Gemma-2-2B. Records are strongest on high-share models and label overlap on low-share models, so a hard choice between them works better than soft blends or residual-based scores ($+9.5$ to $+13.1$ over random, against $+14.9$). Over all four models together, the best single value is $\eta^\ast=0.24$, which we use for the second Gemma-2-2B seed and for every run of the learning-rate study.
\end{revblock}

\begin{revblock}
\section{Additional Results}
\label{app:more}

\subsection{Seeds and share intervals}
 To check that the source share is stable, we retrained all Qwen3-1.7B adapters with two more seeds and scored $200$ examples per target. The share is $0.52$, $0.31$, and $0.38$ on the three seeds. Its $95\%$ interval, from dropping one task at a time, is about $\pm0.2$ to $\pm0.3$ on each run. Shuffling the transfer results gives a share below $0.11$ in $95\%$ of shuffles, and every Qwen3 run is above that. The share on held-out tasks stays at least $0.26$, above the cutoff $\eta^\ast=0.24$, so at $10^{-3}$ the switch uses records on every seed.

\subsection{General value of each dataset}
\Cref{fig:general-value} shows the HodgeRank general value of each text dataset on each of the four models.
\begin{figure}[h]
\renewcommand{\figurename}{\color{revblue}Figure}
\centering
\includegraphics[width=\textwidth]{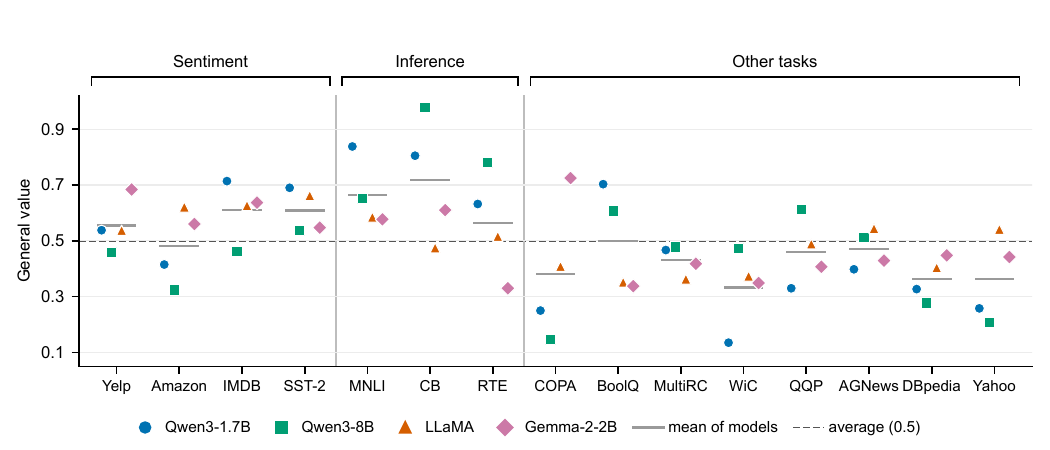}
\caption{\rev{HodgeRank general value of each dataset on each model, where $0.5$ is average. General value sits in a few datasets, and which ones depends on the model.}}
\label{fig:general-value}
\end{figure}

\subsection{Cost of finding a helpful dataset}
\label{app:costfull}
\begin{figure}[h]
\renewcommand{\figurename}{\color{revblue}Figure}
\centering
\includegraphics[width=0.9\textwidth]{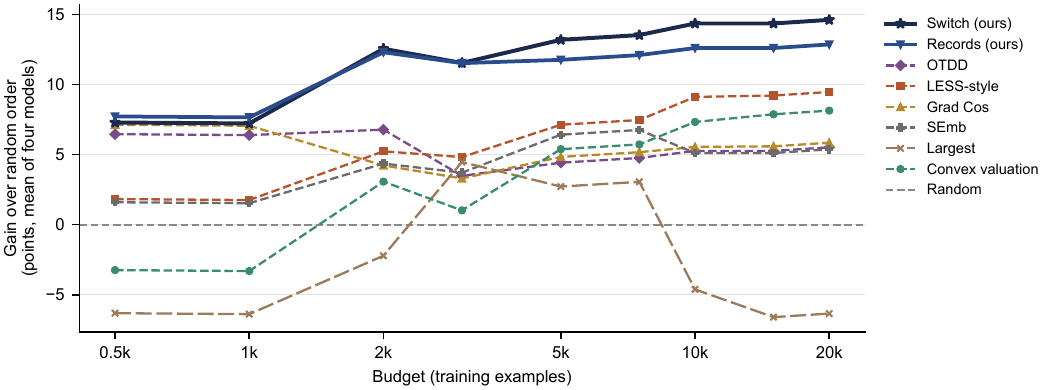}
\caption{\rev{Gain over a random acquisition order under a data budget, with datasets priced by size, averaged over the four models; gain is that of the best dataset acquired so far. Acquiring in the switch's order leads at every budget, with records alone second and every baseline below both.}}
\label{fig:budget}
\end{figure}
\Cref{tab:cost} gives the full comparison summarized in Section~\ref{sec:transfer-pilot}, in which every rule of \Cref{tab:all-rules} tries datasets in its own order until one helps, and random averages over many sampled orders.

\begin{table}[t]
\renewcommand{\tablename}{\color{revblue}Table}
\color{revblue}
\centering
\small
\setlength{\tabcolsep}{4pt}
\begin{tabular}{lccccc}
\toprule
\textbf{Ordering} & \textbf{Tries} & \textbf{Examples (k)} & \textbf{Best after 1} & \textbf{Best after 3} & \textbf{Best after 5} \\
\midrule
\multicolumn{6}{l}{\emph{No target data}} \\
Records (ours) & $\mathbf{6.6}{\scriptstyle\pm1.0}$ & $\mathbf{21.4}{\scriptstyle\pm3.7}$ & $\mathbf{+0.8}{\scriptstyle\pm2.0}$ & $\mathbf{+4.7}{\scriptstyle\pm1.9}$ & $\mathbf{+6.4}{\scriptstyle\pm1.9}$ \\
$\mathcal V$-usable information & $7.5{\scriptstyle\pm0.9}$ & $29.5{\scriptstyle\pm3.0}$ & $-12.6{\scriptstyle\pm2.6}$ & $-2.6{\scriptstyle\pm2.2}$ & $+4.5{\scriptstyle\pm1.8}$ \\
Data-OOB & $8.1{\scriptstyle\pm0.8}$ & $29.6{\scriptstyle\pm3.2}$ & $-9.2{\scriptstyle\pm2.9}$ & $-5.4{\scriptstyle\pm2.8}$ & $+0.7{\scriptstyle\pm1.7}$ \\
Perplexity & $8.0{\scriptstyle\pm0.7}$ & $30.5{\scriptstyle\pm2.3}$ & $-14.7{\scriptstyle\pm1.8}$ & $-6.5{\scriptstyle\pm2.0}$ & $+1.5{\scriptstyle\pm2.0}$ \\
IFD & $8.3{\scriptstyle\pm0.8}$ & $31.4{\scriptstyle\pm2.7}$ & $-12.3{\scriptstyle\pm1.8}$ & $-1.1{\scriptstyle\pm1.4}$ & $+1.5{\scriptstyle\pm1.7}$ \\
Largest first & $8.1{\scriptstyle\pm0.8}$ & $37.4{\scriptstyle\pm2.2}$ & $-18.4{\scriptstyle\pm3.0}$ & $-4.1{\scriptstyle\pm2.2}$ & $-1.7{\scriptstyle\pm2.1}$ \\
\midrule
\multicolumn{6}{l}{\emph{Target label names or task description}} \\
Switch + label overlap (ours) & $\mathbf{6.6}{\scriptstyle\pm1.0}$ & $\mathbf{21.3}{\scriptstyle\pm3.7}$ & $\mathbf{+2.6}{\scriptstyle\pm1.9}$ & $\mathbf{+6.1}{\scriptstyle\pm2.1}$ & $\mathbf{+7.3}{\scriptstyle\pm2.0}$ \\
Label overlap & $7.0{\scriptstyle\pm0.9}$ & $22.6{\scriptstyle\pm3.1}$ & $-1.8{\scriptstyle\pm2.5}$ & $+5.1{\scriptstyle\pm2.6}$ & $+5.8{\scriptstyle\pm2.5}$ \\
Description similarity & $7.0{\scriptstyle\pm0.9}$ & $22.7{\scriptstyle\pm3.1}$ & $-1.6{\scriptstyle\pm2.5}$ & $+5.1{\scriptstyle\pm2.6}$ & $+5.8{\scriptstyle\pm2.5}$ \\
\midrule
\multicolumn{6}{l}{\emph{Target examples}} \\
Switch + LESS-style (ours) & $\mathbf{6.7}{\scriptstyle\pm1.0}$ & $\mathbf{22.1}{\scriptstyle\pm3.6}$ & $\mathbf{+1.5}{\scriptstyle\pm1.8}$ & $\mathbf{+4.7}{\scriptstyle\pm1.7}$ & $\mathbf{+6.9}{\scriptstyle\pm1.9}$ \\
OTDD & $7.2{\scriptstyle\pm1.0}$ & $23.3{\scriptstyle\pm3.5}$ & $-6.5{\scriptstyle\pm2.6}$ & $+3.7{\scriptstyle\pm2.6}$ & $+6.2{\scriptstyle\pm2.6}$ \\
LogME & $6.9{\scriptstyle\pm1.0}$ & $24.5{\scriptstyle\pm3.3}$ & $-6.5{\scriptstyle\pm1.7}$ & $+2.0{\scriptstyle\pm1.8}$ & $+5.6{\scriptstyle\pm2.1}$ \\
LESS-style & $7.1{\scriptstyle\pm0.9}$ & $24.5{\scriptstyle\pm3.4}$ & $-2.6{\scriptstyle\pm2.0}$ & $+3.3{\scriptstyle\pm2.2}$ & $+5.5{\scriptstyle\pm2.4}$ \\
SEmb & $7.0{\scriptstyle\pm1.0}$ & $24.7{\scriptstyle\pm3.4}$ & $-6.7{\scriptstyle\pm3.0}$ & $+1.8{\scriptstyle\pm2.0}$ & $+5.6{\scriptstyle\pm2.3}$ \\
Convex valuation & $7.4{\scriptstyle\pm0.8}$ & $25.0{\scriptstyle\pm2.8}$ & $-3.9{\scriptstyle\pm2.2}$ & $+3.1{\scriptstyle\pm2.4}$ & $+5.0{\scriptstyle\pm2.3}$ \\
Grad Cos & $7.1{\scriptstyle\pm1.0}$ & $25.1{\scriptstyle\pm3.5}$ & $-6.2{\scriptstyle\pm3.6}$ & $+2.9{\scriptstyle\pm2.6}$ & $+4.3{\scriptstyle\pm2.4}$ \\
DSIR & $7.2{\scriptstyle\pm0.8}$ & $25.7{\scriptstyle\pm3.0}$ & $-7.9{\scriptstyle\pm3.7}$ & $+2.5{\scriptstyle\pm2.0}$ & $+4.4{\scriptstyle\pm2.0}$ \\
Text similarity & $7.2{\scriptstyle\pm0.9}$ & $26.0{\scriptstyle\pm2.9}$ & $-9.5{\scriptstyle\pm3.2}$ & $-1.1{\scriptstyle\pm2.2}$ & $+5.9{\scriptstyle\pm1.9}$ \\
LEEP & $7.0{\scriptstyle\pm0.9}$ & $27.0{\scriptstyle\pm3.3}$ & $-4.8{\scriptstyle\pm2.6}$ & $+4.0{\scriptstyle\pm2.6}$ & $+5.6{\scriptstyle\pm2.4}$ \\
\midrule
Random & $7.9{\scriptstyle\pm0.8}$ & $28.1{\scriptstyle\pm2.7}$ & $-12.4{\scriptstyle\pm1.7}$ & $-2.2{\scriptstyle\pm1.2}$ & $+1.9{\scriptstyle\pm1.4}$ \\
\bottomrule
\end{tabular}
\caption{\rev{Cost of finding a helpful dataset (gain above $+1$ over the base model), over four models and $15$ targets. Tries and examples count the datasets and examples used until one helps, best after $k$ is the best gain among the first $k$, $\pm$ is the standard error, and bold marks each group's best. In every group, our rule needs the fewest tries and examples on average, though by less than one standard error; its clearer advantage is the first pick.}}
\label{tab:cost}
\end{table}

\subsection{Exact match and pilot records with T5}
\label{app:exp}
\paragraph{Exact match inflates general value.} Exact match credits a source for teaching the target's answer words, a skill that helps most targets alike, while rank classification scores only what the data adds to task knowledge. On the same adapters, the source share is $75.5\%$, $79.4\%$, and $75.8\%$ on Qwen3-1.7B, Qwen3-8B, and LLaMA under exact match, and $52.5\%$, $44.4\%$, and $10.4\%$ under rank classification. Exact match on only the $200$ items used for rank classification changes the share by at most $5$ points, so the drop comes from the scoring rule, which on LLaMA mostly measured answer format.

\paragraph{Pilot records with T5.} T5 is scored by exact match, so this test uses exact match for every model. Pilot records carry over much less well between T5 and the decoder-only models. A T5 pilot falls well below each decoder-only model's own records, near the baselines on LLaMA and below the best baselines on the two Qwen3 models, and a Qwen3-1.7B pilot picks poorly for T5 targets (Figure~\ref{fig:pilot-t5}). Each model's own records still recover its rankings better than any baseline, except for one T5 target. T5 is an encoder-decoder model, and its general ordering differs from that of the decoder-only models, so a pilot should come from the same architecture family as the target model, as Qwen3-1.7B does for Qwen3-8B.

\begin{figure}[t]
\renewcommand{\figurename}{\color{revblue}Figure}
    \centering
    \includegraphics[width=\linewidth]{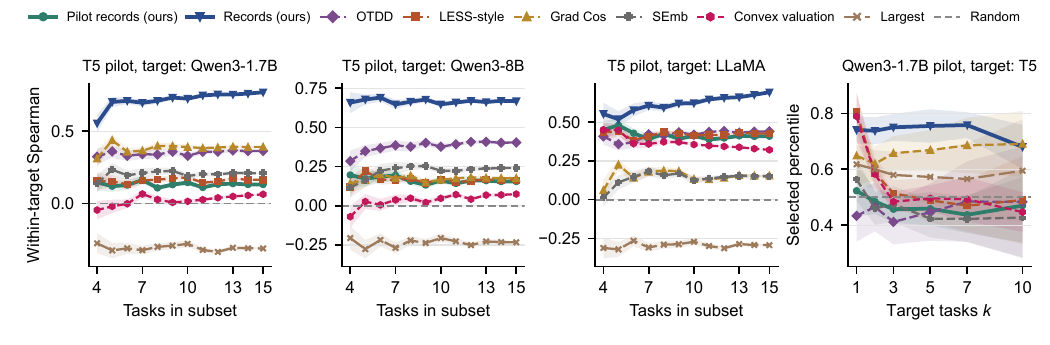}
    \caption{\rev{Pilot records between T5 and the decoder-only models under exact match. Each model's own records rank best, apart from one T5 target, where LESS-style and convex valuation pick slightly better, but a pilot from another architecture falls well below the target model's own records, at or below the best baselines.}}
    \label{fig:pilot-t5}
\end{figure}

\subsection{Scope checks}
\label{app:scope}
\paragraph{New task families.} We group the $15$ tasks into sentiment (Yelp, Amazon, IMDB, SST-2), inference (MNLI, CB, RTE), topic (DBpedia, AG News, Yahoo), and other tasks (QQP, MultiRC, BoolQ, WiC, COPA). For each target, the strict test removes its whole family both from the past tasks that build records and from the candidates, so neither the records nor the chosen dataset has seen a task of that family. The second test removes the family only from the past tasks and keeps all other datasets as candidates. \Cref{tab:family} reports both. Under the strict test, records gain $12.2$, $5.9$, $8.8$, and $8.3$ points on sentiment, inference, topic, and other targets, so they need no past task of the target's kind.

\begin{table}[h]
\renewcommand{\tablename}{\color{revblue}Table}
\color{revblue}
\centering
\small
\setlength{\tabcolsep}{5pt}
\resizebox{\linewidth}{!}{%
\begin{tabular}{lcccccc}
\toprule
\textbf{Rule} & \textbf{Qwen3-1.7B} & \textbf{Qwen3-8B} & \textbf{LLaMA} & \textbf{Gemma-2-2B} & \textbf{Mean gain} & \textbf{Regret@1 (\%)} \\
\midrule
\multicolumn{7}{l}{\emph{All other datasets are candidates}} \\
Records, one task held out & $+13.5$ & $+23.8$ & $+6.9$ & $+8.3$ & $+13.1{\scriptstyle\pm1.9}$ & $13.3$ \\
Records, family held out from past tasks & $+11.3$ & $+23.8$ & $-3.1$ & $+5.2$ & $+9.3{\scriptstyle\pm1.6}$ & $19.4$ \\
\midrule
\multicolumn{7}{l}{\emph{Strict: family also removed from the candidates}} \\
Records (ours) & $+7.6$ & $+20.2$ & $-1.1$ & $+9.2$ & $\mathbf{+9.0}{\scriptstyle\pm1.2}$ & $\mathbf{15.7}$ \\
Label overlap & $+6.9$ & $+0.6$ & $+2.7$ & $+8.0$ & $+4.5{\scriptstyle\pm2.5}$ & $21.2$ \\
Convex valuation & $-1.9$ & $+1.8$ & $-1.8$ & $-0.5$ & $-0.6{\scriptstyle\pm1.4}$ & $29.8$ \\
Largest & $-5.9$ & $-8.2$ & $-2.1$ & $-0.6$ & $-4.2{\scriptstyle\pm1.7}$ & $34.4$ \\
Oracle & $+20.2$ & $+23.8$ & $+12.0$ & $+14.4$ & $+17.6{\scriptstyle\pm2.0}$ & $0.0$ \\
\bottomrule
\end{tabular}}
\caption{Records still work when the target's whole task family is unseen. Gain over random (accuracy points), $\pm$ standard error over the $15$ targets; Regret@1 is the accuracy lost against the best candidate, in \% of the best. In the strict block, random and oracle are taken over the remaining datasets, and bold marks the best rule other than the oracle. Records beat random under both tests ($p<0.001$) and beat convex valuation and largest under the strict test ($p<0.001$); their lead over label overlap ($4.4$ points) is not significant ($p=0.10$).}
\label{tab:family}
\end{table}

\paragraph{Noise in the residual.} \Cref{tab:seed-parts} correlates each part of the decomposition between training seeds of Qwen3-1.7B, using the runs of \Cref{tab:lr}. All correlations exceed every one of $2{,}000$ task relabelings ($p<0.001$). Directional match differs from half the asymmetry residual $r$ only by $(s_i-s_j)/N$, and the two give the same correlations, so we report them in one row of \Cref{tab:seed-parts}.

\begin{table}[h]
\renewcommand{\tablename}{\color{revblue}Table}
\color{revblue}
\centering
\small
\begin{tabular}{lcc}
\toprule
\textbf{Part} & \textbf{Rate $10^{-3}$ (3 seeds)} & \textbf{Rate $2\times10^{-4}$ (3 seeds)} \\
\midrule
General value $s$ & $0.69$ ($0.58$--$0.75$) & $0.76$ ($0.66$--$0.84$) \\
All matched value $E$ & $0.51$ ($0.45$--$0.55$) & $0.78$ ($0.77$--$0.78$) \\
Mutual match $M$ & $0.59$ ($0.53$--$0.63$) & $0.81$ ($0.78$--$0.83$) \\
Directional match $K$ and residual $r$ & $0.41$ ($0.34$--$0.47$) & $0.74$ ($0.72$--$0.77$) \\
\bottomrule
\end{tabular}
\caption{Pearson correlation of each part between seeds, mean over seed pairs (range in parentheses). All parts, matched value included, are stable across seeds, so they reflect data, not noise.}
\label{tab:seed-parts}
\end{table}

\paragraph{Ablations of records and the switch.} \Cref{tab:history} compares records with rules that average raw results over the same past targets, and the switch with other ways to combine records and label overlap. The cross-validated switch picks, for each model, whichever of records and label overlap selects better on the past targets. The general-fraction switch uses the general part's share of all variation instead of the source share, and the rank sum adds the two rules' ranks.

\begin{table}[h]
\renewcommand{\tablename}{\color{revblue}Table}
\color{revblue}
\centering
\small
\setlength{\tabcolsep}{4pt}
\resizebox{\linewidth}{!}{%
\begin{tabular}{lcccccc}
\toprule
\textbf{Rule} & \textbf{Qwen3-1.7B} & \textbf{Qwen3-8B} & \textbf{LLaMA} & \textbf{Gemma-2-2B} & \textbf{Mean gain} & \textbf{$p$ vs.\ ours} \\
\midrule
Records (ours) & $+13.5$ & $+23.8$ & $+6.9$ & $+8.3$ & $\mathbf{+13.1}{\scriptstyle\pm1.9}$ & \\
Mean gain over base model & $+12.5$ & $+23.8$ & $+3.0$ & $+6.1$ & $+11.4{\scriptstyle\pm1.6}$ & $0.069$ \\
Mean raw accuracy & $+10.7$ & $+23.8$ & $+2.8$ & $+2.8$ & $+10.0{\scriptstyle\pm1.3}$ & $0.024$ \\
Win rate over base model & $+12.1$ & $+18.8$ & $-1.1$ & $+5.2$ & $+8.7{\scriptstyle\pm1.1}$ & $<0.001$ \\
\midrule
Switch, share (ours) & $+13.5$ & $+23.8$ & $+9.2$ & $+13.0$ & $\mathbf{+14.9}{\scriptstyle\pm2.2}$ & \\
Switch, general fraction & $+13.5$ & $+23.8$ & $+9.2$ & $+12.6$ & $+14.8{\scriptstyle\pm2.8}$ & $0.90$ \\
Switch, cross-validated & $+10.1$ & $+23.8$ & $+9.2$ & $+12.6$ & $+13.9{\scriptstyle\pm3.0}$ & $0.56$ \\
Rank sum of records and label overlap & $+11.9$ & $+11.3$ & $+7.3$ & $+7.7$ & $+9.5{\scriptstyle\pm1.9}$ & $0.020$ \\
\bottomrule
\end{tabular}}
\caption{Ablations, gain over random (accuracy points) with each task held out in turn, $\pm$ standard error over targets. Upper block: other ways to summarize the same past results, where ranking within targets (records) gains most. Lower block: other ways to combine records with label overlap, where a switch on the share does at least as well as the alternatives and blending the two rankings does worse. Bold marks each block's best mean, and $p$ is a paired sign-flip test against its first row.}
\label{tab:history}
\end{table}

\paragraph{Incomplete records.} On complete records the HodgeRank ordering equals the average rank, so we also test records with $30\%$, $50\%$, or $70\%$ of past results missing, either at random or with strong datasets tested mostly on hard targets. HodgeRank stays as accurate as the average of the observed percentiles when results are missing, within $-0.9$ to $+0.6$ points across these six settings, and adds the residual and the source share on top of the ordering, which a plain average lacks.

\paragraph{Pretraining exposure.} A target seen in pretraining raises every candidate alike, but adapter training could still interact with that exposure. As a proxy, we split each model's targets by the base model's own zero-shot accuracy. On the half where the base model is weakest, and exposure least likely, records gain $9.8$ points over random ($95\%$ interval $4.7$ to $15.5$), and on the other half they gain $16.9$. Six math sources were released after Gemma-2-2B and cannot be in its pretraining data, and records still rank datasets best on Gemma-2-2B, with weighted $\tau$ $0.49$ against at most $0.28$ (\Cref{tab:math-models}).

\paragraph{Training budget.} Records do not reflect the training budget. Retraining all $15$ Qwen3-1.7B adapters on the same $3.7\times10^5$ tokens each, by subsampling large datasets and repeating small ones, gives records that gain $11.0\pm3.2$ points over random ($p=0.006$, against $10.5$ for the original run with the same seed), with general values that correlate at $0.79$ with the original ones. Among the seven datasets of exactly $2{,}000$ examples, which receive equal training steps on every model but LLaMA, records beat random by $7.5$ points ($p<0.001$). Over all datasets, general value with dataset size regressed out still gains $11.2$ points ($p<0.001$), against $-6.1$ for the largest.

\subsection{Records' picks without shared labels}
\label{app:examples}
\Cref{tab:examples} lists, for each model, how often records pick a dataset that shares no label with the target, how often such picks beat random, and the largest gain among them with its task types.
\begin{table}[h]
\renewcommand{\tablename}{\color{revblue}Table}
\color{revblue}
\centering
\footnotesize
\setlength{\tabcolsep}{3.5pt}
\begin{tabular}{lccclll}
\toprule
& \multicolumn{3}{c}{\textbf{Picks with no shared label}} & \multicolumn{3}{c}{\textbf{Largest gain among them}} \\
\cmidrule(lr){2-4}\cmidrule(lr){5-7}
\textbf{Model} & \textbf{Count} & \textbf{Beat random} & \textbf{Mean gain} & \textbf{Source $\rightarrow$ target} & \textbf{Task types} & \textbf{Gain} \\
\midrule
Qwen3-1.7B & $10/15$ & $9/10$ & $+12.7\pm2.8$ & MNLI $\rightarrow$ DBpedia & inference $\rightarrow$ topic & $+26.0$ \\
Qwen3-8B & $10/15$ & $10/10$ & $+21.3\pm2.0$ & CB $\rightarrow$ COPA & inference $\rightarrow$ causal & $+29.6$ \\
LLaMA & $13/15$ & $8/13$ & $+4.0\pm3.6$ & SST-2 $\rightarrow$ DBpedia & sentiment $\rightarrow$ topic & $+40.3$ \\
Gemma-2-2B & $15/15$ & $12/15$ & $+8.3\pm2.5$ & COPA $\rightarrow$ IMDB & causal $\rightarrow$ sentiment & $+25.7$ \\
\bottomrule
\end{tabular}
\caption{\rev{Records' picks that share no label with the target. Most still beat random, so general value is distinct from label sharing. Gain is accuracy points over random, $\pm$ standard error.}}
\label{tab:examples}
\end{table}

\subsection{Training examples before a helpful dataset}
\label{app:cost}
\rev{Trying datasets in ranked order until one gains more than one point over the base model, records need $43\%$ fewer training examples than largest-first and fewer than every target-free rule ($p\le0.003$). They also need fewer than LogME, SEmb, Grad Cos, DSIR, text similarity, and LEEP ($p\le0.028$), and fewer than LESS-style, OTDD, and convex valuation without significance ($p=0.06$ to $0.09$). Our rule is best on every column in every group, and the switch with label overlap is best overall (\Cref{tab:cost} in Appendix~\ref{app:costfull}). Our three rules are the only ones whose first pick improves on the base model, by $0.8$ to $2.6$ points, while the first pick of every baseline loses $1.6$ to $18.4$ points. The closest baselines are label overlap and description similarity ($22{,}591$ and $22{,}682$ examples), the signal the switch falls back to. The target-free quality scores need $29{,}499$ to $31{,}391$ examples, more than a random order ($28{,}075$), so a dataset's own quality does not show whether it helps other tasks.}

\subsection{Math fine-tuning library}
\label{app:math}
\paragraph{Datasets.} The library has $28$ training sources. Seventeen are common math SFT and benchmark training sets: the seven MATH subjects, GSM8K, AQuA, MathQA, TAL-SCQ5K (English), MetaMathQA, Orca-Math, NuminaMath-CoT, MathInstruct, DART-Math (hard), and Camel-math. Eleven were added by a fixed rule, chosen before their results were seen: popular English math datasets that are very large ($\ge10^5$ examples), uncurated (web-extracted, raw web text, or automatically synthesized), or known for long answers, and the small curated LIMO as a size contrast. They are OpenMathInstruct-1 and -2, AceMath, MetaMathQA-R1, WebInstructSub, InfinityMATH, MathPile (Common Crawl web text, trained as next-token continuation), OpenR1-Math, OpenThoughts-math, Bespoke-Stratos, and LIMO. We sample $4{,}000$ training examples per source (all of LIMO's $617$ after holding out $200$).

\paragraph{Training and evaluation.} Each source trains one rank-$16$ LoRA adapter on all attention and MLP projections of Qwen3-1.7B-Base for exactly $10^6$ tokens, with AdamW, a constant learning rate of $5\times10^{-4}$, and loss on answer tokens only, repeating examples when a dataset is small. Sequences are capped at $1{,}024$ tokens, and at $2{,}048$ for the eleven added sources so that long traces are not cut short. The $15$ targets are GSM8K, SVAMP, ASDiv, MetaMathQA, the seven MATH subjects, NuminaMath, AQuA, MathQA, and TAL-SCQ5K, with $100$ test problems each; SVAMP and ASDiv are never trained on. Free-form targets are graded by the final number or the boxed expression of a greedy generation of up to $1{,}024$ tokens; multiple-choice targets are scored by option likelihood, as in the main experiments. The source share uses the $13$ tasks that are both sources and targets, with percentiles recomputed among these $13$ so that Proposition~\ref{prop:source-general-identification} applies exactly.

\paragraph{Baselines.} Largest uses each dataset's published size. Perplexity, IFD, and $\mathcal V$-usable information are computed with the base model on $100$ examples per source. Text similarity, SEmb, DSIR, and description similarity use the target's prompts or a one-line description from its dataset card. Label overlap becomes answer-type overlap (number, letter choice, expression, code, text). LESS-style, Grad Cos, and convex valuation use count-sketched gradients of the base model's last two MLP layers on $60$ examples per dataset, and OTDD uses an entropic optimal-transport distance between embedding sets without labels. Data-OOB, LogME, and LEEP need class labels and do not apply to free-form answers. \Cref{tab:math-all} reports every rule on this library.

\begin{table}[h]
\renewcommand{\tablename}{\color{revblue}Table}
\color{revblue}
\centering
\small
\setlength{\tabcolsep}{4pt}
\resizebox{\linewidth}{!}{%
\begin{tabular}{lcccccc}
\toprule
\textbf{Rule} & \textbf{First pick} & \textbf{Best of 3} & \textbf{Catalog of 5} & \textbf{Catalog of 8} & \textbf{Rank corr.} & \textbf{Regret@1 (\%)} \\
\midrule
Records (ours) & $\mathbf{+17.0}$ & $\mathbf{+18.3}$ & $\mathbf{+10.4}$ & $\mathbf{+12.5}$ & $\mathbf{0.64}$ & $\mathbf{5.0}$ \\
Perplexity & $\mathbf{+17.0}$ & $+17.5$ & $+4.4$ & $+6.0$ & $0.34$ & $\mathbf{5.0}$ \\
Largest dataset & $+11.9$ & $+12.4$ & $+4.2$ & $+5.1$ & $0.16$ & $14.2$ \\
Text similarity & $-0.1$ & $+10.2$ & $+2.9$ & $+2.7$ & $0.13$ & $32.3$ \\
OTDD (label-free) & $+1.6$ & $+12.6$ & $+2.2$ & $+2.6$ & $0.13$ & $31.2$ \\
Grad Cos & $+2.0$ & $+6.9$ & $+2.1$ & $+2.6$ & $0.09$ & $31.4$ \\
SEmb & $+1.8$ & $+10.6$ & $+2.0$ & $+2.6$ & $0.11$ & $29.9$ \\
Answer-type overlap & $+2.8$ & $+4.5$ & $+1.6$ & $+0.9$ & $0.24$ & $28.8$ \\
Convex valuation & $+1.9$ & $+6.9$ & $+0.9$ & $+1.8$ & $0.03$ & $30.2$ \\
Description similarity & $+4.1$ & $+6.5$ & $+0.3$ & $+0.3$ & $0.15$ & $28.3$ \\
IFD & $+4.9$ & $+16.2$ & $0.0$ & $-0.1$ & $-0.11$ & $22.5$ \\
LESS-style & $-3.7$ & $+4.1$ & $-1.0$ & $-1.9$ & $-0.02$ & $38.7$ \\
Longest answers & $-2.7$ & $-1.9$ & $-1.3$ & $-3.8$ & $0.02$ & $38.7$ \\
DSIR & $+4.9$ & $+8.9$ & $-2.4$ & $-1.2$ & $-0.05$ & $22.5$ \\
$\mathcal V$-usable information & $-7.3$ & $+4.9$ & $-3.0$ & $-3.7$ & $-0.10$ & $46.0$ \\
\bottomrule
\end{tabular}}
\caption{All rules on the math library (seed $0$), averaged over $15$ held-out targets; gains are accuracy points over random. Catalogs draw $300$ random sets of candidates per target. Rank corr.\ is Spearman between scores and target accuracy. Against every baseline, records are significantly better on catalogs of five and eight and rank correlation, and on regret against all but perplexity, which ties them (paired sign-flip $p\le0.026$), and on the first pick against all but perplexity ($p\le0.009$).}
\label{tab:math-all}
\end{table}

\begin{table}[h]
\renewcommand{\tablename}{\color{revblue}Table}
\color{revblue}
\centering
\small
\setlength{\tabcolsep}{4pt}
\begin{tabular}{lcccccccc}
\toprule
 & \multicolumn{2}{c}{\textbf{Qwen3-0.6B}} & \multicolumn{2}{c}{\textbf{Qwen3-1.7B}} & \multicolumn{2}{c}{\textbf{Qwen3-8B}} & \multicolumn{2}{c}{\textbf{Gemma-2-2B}} \\
\cmidrule(lr){2-3}\cmidrule(lr){4-5}\cmidrule(lr){6-7}\cmidrule(lr){8-9}
\textbf{Rule} & Gain & W.\ $\tau$ & Gain & W.\ $\tau$ & Gain & W.\ $\tau$ & Gain & W.\ $\tau$ \\
\midrule
Records (ours) & $+14.0$ & $\mathbf{0.63}$ & $+15.7$ & $\mathbf{0.58}$ & $+13.8$ & $\mathbf{0.57}$ & $\mathbf{+7.2}$ & $\mathbf{0.49}$ \\ \midrule
Perplexity & $\mathbf{+14.3}$ & $0.26$ & $\mathbf{+15.8}$ & $0.32$ & $\mathbf{+16.0}$ & $0.29$ & $+3.7$ & $0.24$ \\
Largest dataset & $+11.8$ & $0.26$ & $+11.1$ & $0.27$ & $+11.0$ & $0.18$ & $\mathbf{+7.2}$ & $0.28$ \\
Longest answers & $+2.1$ & $0.08$ & $-2.7$ & $0.04$ & $-2.6$ & $0.02$ & $+0.5$ & $-0.04$ \\
IFD & $+12.2$ & $0.08$ & $+6.2$ & $-0.01$ & $+10.4$ & $-0.02$ & $-7.3$ & $-0.17$ \\
$\mathcal V$-usable information & $-7.8$ & $-0.27$ & $-7.8$ & $-0.22$ & $-27.8$ & $-0.24$ & $-7.9$ & $-0.03$ \\
Description similarity & $+5.2$ & $0.02$ & $+4.4$ & $0.05$ & $+5.2$ & $0.05$ & $+5.2$ & $0.11$ \\
Answer-type overlap & $+0.6$ & $0.15$ & $+3.2$ & $0.13$ & $+4.8$ & $0.18$ & $+4.2$ & $0.18$ \\
LESS-style & $-1.1$ & $-0.06$ & $-3.3$ & $-0.09$ & $-12.4$ & $-0.10$ & $-5.2$ & $0.05$ \\
Grad Cos & $+3.4$ & $0.06$ & $+2.2$ & $0.02$ & $-0.3$ & $0.02$ & $-0.3$ & $0.14$ \\
OTDD (label-free) & $+4.0$ & $0.10$ & $+1.3$ & $0.13$ & $+4.2$ & $0.18$ & $+2.4$ & $0.19$ \\
SEmb & $+1.4$ & $0.09$ & $+1.8$ & $0.11$ & $+5.1$ & $0.14$ & $+2.1$ & $0.26$ \\
DSIR & $+12.2$ & $0.13$ & $+6.2$ & $-0.01$ & $+10.4$ & $-0.02$ & $-7.3$ & $-0.08$ \\
Text similarity & $+2.2$ & $0.15$ & $+0.3$ & $0.13$ & $+3.7$ & $0.12$ & $+1.9$ & $0.23$ \\
Convex valuation & $+3.5$ & $0.04$ & $+2.9$ & $0.01$ & $+7.4$ & $0.06$ & $+2.6$ & $0.12$ \\
\bottomrule
\end{tabular}
\caption{Math library on four models: gain of the first pick over random (points) and weighted Kendall's $\tau$ of the ranking, averaged over $15$ held-out targets (Qwen3-1.7B also over two seeds). Shares are $0.36$ (Qwen3-0.6B), $0.34$ and $0.48$ (Qwen3-1.7B), $0.26$ (Qwen3-8B), and $0.28$ (Gemma-2-2B). On weighted $\tau$ and NDCG, records beat every baseline on every model ($p\le0.005$). IFD and DSIR both pick MathPile first on every target, so their first-pick gains match.}
\label{tab:math-models}
\end{table}

\paragraph{Other models and shorter runs.} Qwen3-0.6B, Qwen3-8B, and Gemma-2-2B train the same $28$ adapters with the same recipe and one seed and are scored on the same targets (\Cref{tab:math-models}); Gemma-2-2B uses micro-batches of $2{,}048$ tokens to fit memory. For pilot records, values from one model rank the datasets for another and are judged by the larger model's accuracy. For shorter runs, each of the $17$ common sources saves an adapter after $10^5$ of its $10^6$ tokens, and records from these adapters are judged by the accuracy of complete runs, averaged over both training seeds.
\paragraph{Further checks.} Records built only from targets of the other family (MATH subjects versus the rest) gain $12.7$ points ($p<0.001$), and $8.7$ when the target's family is also removed from the candidates ($p<0.001$). Held-out loss on reference answers is a poor stand-in for accuracy on math: records built from loss gain only $1.0$ point, since loss rewards matching each dataset's solution style rather than solving the problem. The most generally valuable sources are AceMath, OpenMathInstruct-2, OpenThoughts-math, DART-Math, and NuminaMath; the long-trace corpora OpenR1-Math, MetaMathQA-R1, and Bespoke-Stratos rank low, which may partly reflect that their traces exceed our length caps. The share is $0.34$, and $0.32$--$0.44$ when any one task is dropped. A second training seed of all $28$ adapters gives the same picture: records gain $14.4$ points over random ($p<0.001$), beat the largest dataset by $4.0$ ($p=0.037$), keep a rank correlation of $0.66$, and gain $6.5$ under the strict family holdout ($p=0.004$), with a share of $0.48$ ($0.40$--$0.56$).
\subsection{Combining two datasets}
\label{app:mix}
\paragraph{Setting.} Models are often trained on a mixture of datasets rather than on one. We trained Qwen3-1.7B on all $105$ pairs of the $15$ text datasets, each mixture taking a random half of each of its two datasets and using the single-dataset recipe. Predictions use only single-dataset records, and the trained mixtures serve only to check them. Each task is held out in turn and removed from the records before predicting, so no prediction uses the held-out task or any trained mixture.

\paragraph{Two predictions from the two parts of value.} General value predicts how good a mixture will be: a pair is scored by the mean general value of its two datasets. Matched value predicts whether two datasets overlap. Two datasets whose matched value falls on the same tasks are \emph{redundant}, since mixing them adds little, and two whose matched value falls on different tasks are \emph{complementary}. A pair is scored by how much the matched-value profiles of its two datasets differ.

\begin{table}[h]
\renewcommand{\tablename}{\color{revblue}Table}
\color{revblue}
\centering
\small
\setlength{\tabcolsep}{4pt}
\begin{tabular}{lccc}
\toprule
\textbf{Rule} & \textbf{Top 10 vs.\ average} & \textbf{Top 10 vs.\ bottom 10} & \textbf{Tasks ranked right} \\
\midrule
Records: general value (ours) & $\mathbf{+8.5}$ & $\mathbf{+14.7}$ & $\mathbf{15}$ \\
LESS-style$^\dagger$ & $+5.7$ & $+7.9$ & $8$ \\
Word similarity to target$^\dagger$ & $+5.1$ & $+6.4$ & $11$ \\
Convex valuation pair weight$^\dagger$ & $+4.6$ & $+5.6$ & $9$ \\
Embedding similarity to target$^\dagger$ & $+1.2$ & $+1.2$ & $9$ \\
Different task groups & $-0.9$ & $+1.3$ & $9$ \\
Larger datasets & $-5.6$ & $-8.7$ & $2$ \\
\bottomrule
\end{tabular}
\caption{Picking good mixtures. Each rule ranks the $91$ pairs that exclude the held-out task; columns give the accuracy gain on that task of its top ten pairs over an average pair and over its bottom ten pairs (points), and the number of the $15$ held-out tasks on which its ranking correlates positively with mixture gain. A random ranking scores $0$ on the first two columns. $^\dagger$Uses data of the held-out task. Records beat their bottom ten on $14$ of $15$ tasks (paired Wilcoxon $p=0.0002$).}
\label{tab:mix-pick}
\end{table}

\paragraph{Picking good mixtures.} General value ranks better mixtures higher on all $15$ held-out tasks (\Cref{tab:mix-pick}). Its top ten pairs gain $8.5$ points more than an average pair and $14.7$ more than its bottom ten. It beats LESS-style, convex valuation, and similarity to the target, which all use data of the held-out task, while records use none. Pairs of large datasets mix worst, so dataset size is no guide.

\begin{table}[h]
\renewcommand{\tablename}{\color{revblue}Table}
\color{revblue}
\centering
\small
\setlength{\tabcolsep}{5pt}
\begin{tabular}{lcc}
\toprule
\textbf{Rule} & \textbf{Gain over average of the two} & \textbf{Gain over better of the two} \\
\midrule
Matched-value profiles (ours) & $\mathbf{+4.9}$ & $\mathbf{+5.0}$ \\
Raw gain profiles (no split) & $+2.2$ & $+0.9$ \\
Gradient dissimilarity (convex valuation) & $+4.6$ & $+3.3$ \\
Different task groups & $+4.0$ & $-0.7$ \\
Covering each other's weak tasks & $+1.3$ & $+3.0$ \\
Word dissimilarity & $+2.7$ & $+2.1$ \\
Embedding dissimilarity & $+0.1$ & $-1.2$ \\
\bottomrule
\end{tabular}
\caption{Finding complementary pairs. Each rule ranks pairs from most complementary to most redundant; entries are how much more its ten most complementary pairs gain on the held-out task than its ten most redundant pairs (points), measured against the average and against the better of each pair's two datasets alone. A random ranking scores $0$. Matched-value profiles separate the two ends on $12$ of $15$ held-out tasks for both measures (paired Wilcoxon $p=0.0009$ and $p=0.002$).}
\label{tab:mix-relation}
\end{table}

\begin{figure}[!htbp]
\renewcommand{\figurename}{\color{revblue}Figure}
\centering
\includegraphics[width=\textwidth]{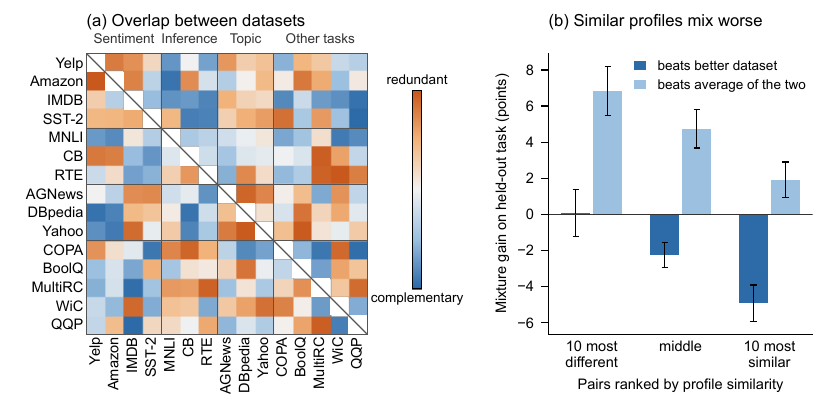}
\caption{\rev{(a) Overlap between datasets. Below the diagonal, predicted from single-dataset records by the similarity of matched-value profiles; above it, measured on the trained mixtures as how far each mixture falls short of what its two datasets' general value predicts. Colors show each pair's rank among the $105$ pairs. (b) Mixture gain on held-out tasks for pairs grouped by profile similarity, with standard errors over the $15$ tasks.}}
\label{fig:mix-map}
\end{figure}

\paragraph{Finding complementary pairs.} The ten pairs that records call most complementary beat the better of their two datasets by $5.0$ points more than the ten they call most redundant (\Cref{tab:mix-relation}, \Cref{fig:mix-map}b). Separating general value first is what makes this work. Profiles of raw gains give only $0.9$ points, because two strong datasets look alike simply by being strong, and task groups cannot tell whether a mixture beats its better dataset. Gradient dissimilarity, the redundancy term of convex valuation, comes close on the first measure but not the second. The map in \Cref{fig:mix-map}a agrees with task groups where they apply, such as Yelp with Amazon and DBpedia with Yahoo, and also finds pairs that task groups miss. QQP with MultiRC and RTE with MultiRC are redundant, and QQP with IMDB is complementary, both predicted and in the trained mixtures, so records reveal relations labels miss.
\end{revblock}

\end{document}

%% file: math_commands.tex
\usepackage{amsmath,amsfonts,bm}

\def\eqref#1{equation~\ref{#1}}
\def\1{\bm{1}}

\DeclareMathAlphabet{\mathsfit}{\encodingdefault}{\sfdefault}{m}{sl}
\SetMathAlphabet{\mathsfit}{bold}{\encodingdefault}{\sfdefault}{bx}{n}